\pdfoutput=1
\documentclass[11pt]{article}
\usepackage[margin=1in]{geometry}
\usepackage[T1]{fontenc}
\usepackage[utf8]{inputenc}
\usepackage[expansion=false]{microtype}
\usepackage{amsmath,amssymb,amsfonts}
\usepackage{booktabs}
\usepackage{array}
\usepackage{multirow}
\usepackage{graphicx}
\usepackage{xcolor}
\usepackage[labelfont=bf,skip=6pt]{caption}
\usepackage{placeins}
\usepackage[numbers,sort&compress]{natbib}
\usepackage{hyperref}

\hypersetup{
    colorlinks=true,
    linkcolor=blue!55!black,
    citecolor=teal!55!black,
    urlcolor=blue!60!black
}


\newcommand{\dewm}{\textsc{DEWM}}
\newcommand{\dewmacc}{\textsc{DEWM-Acc}}
\newcommand{\dewminv}{\textsc{DEWM-Inv}}
\newcommand{\eventdata}{\mbox{\textsc{EventManip}}}
\newcommand{\blcite}[2]{{\normalfont\footnotesize\hyperlink{cite.#1}{\textcolor{blue!45!black}{(#2)}}}\nocite{#1}}
\newcommand{\blcitetwo}[4]{{\normalfont\footnotesize\textcolor{blue!45!black}{(\hyperlink{cite.#1}{\textcolor{blue!45!black}{#2}}, \hyperlink{cite.#3}{\textcolor{blue!45!black}{#4}})}}\nocite{#1}\nocite{#3}}

\title{\textbf{DEWM: Disentangling Physical Dynamics from Sensor Thresholds in Event-Based World Models for Robotic Manipulation}}

\author{
  Ke Luo \qquad Wei Zhai$^{*}$ \qquad Yang Cao$^{*}$\\[4pt]
  University of Science and Technology of China\\[3pt]
  \small\texttt{luoke@mail.ustc.edu.cn, wzhai056@ustc.edu.cn, forrest@ustc.edu.cn}\\[2pt]
  \small $^{*}$Corresponding authors
}
\date{}

\begin{document}
\maketitle

\begin{abstract}
Event cameras capture rapid robotic contact at microsecond temporal resolution without the motion blur of frame-based cameras. However, event rates depend as strongly on sensor sensitivity as on physical velocity: variations in ambient illumination, surface reflectance, or contrast threshold $C$ transform the same robotic manipulation trajectory into either sparse contours or dense event clouds. Existing event world models fail in two contrasting regimes. Models that reconstruct raw event counts from a single latent state confound camera sensitivity with object velocity, drifting under unseen thresholds and inverting candidate action rankings, whereas reconstruction-free approaches collapse toward nearly constant predictions. We introduce \textbf{\eventdata}, a manipulation benchmark pairing five contrast thresholds across identical 100 and 1600~Hz robot motions alongside shared-history counterfactual action branches, and propose the Disentangled Event World Model (\textbf{\dewm}). \dewm{} normalizes event rates over active cells, aligns latent states and object-edge predictions across paired thresholds so forecasts and linear 3D readouts stay stable when camera sensitivity changes, adds cross-view swapped count prediction to retain fine motion cues for action comparison and sudden threshold switches, and predicts future motion from physical state $z_t$ alone using multi-scale displacement and direction losses. Across synthetic manipulation benchmarks, real Prophesee Gen3 (\textsc{EVIMO2}) thinning and noise tests, and closed-loop ManiSkill3 pushing, \dewm{} reduces unseen-threshold drift by 2.3--3.4$\times$ (to 0.29~cm on held-out 100~Hz tests), lowers action-branch trajectory error to 8.15~cm with 0.22~cm threshold shift, reduces event-thinning and noise drift on real \textsc{EVIMO2} streams to 1.33--1.59~cm, and reduces closed-loop control drift by 23\%--27\% relative to baselines (92.2\% success). Our project page is available at \href{https://fateaxs.github.io/DEWM/}{\texttt{https://fateaxs.github.io/DEWM/}}.
\end{abstract}

\section{Introduction}

\begin{figure}[!htbp]
    \centering
    \includegraphics[width=\textwidth]{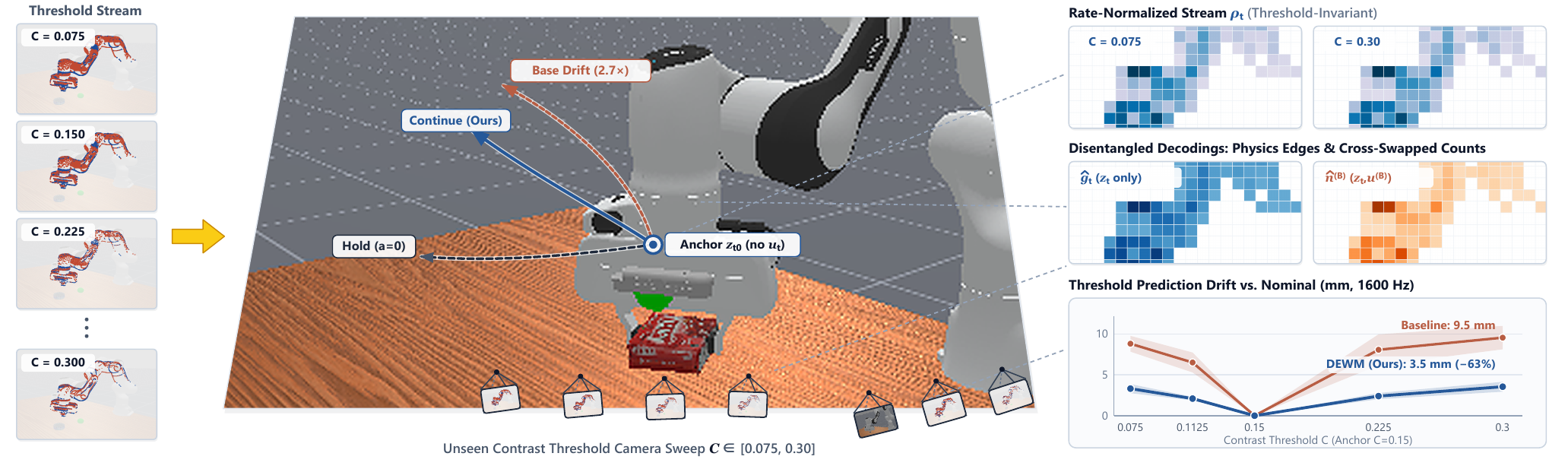}
    \caption{\textbf{Threshold--Velocity Confounding and the \dewm{} Solution.} \emph{Left:} Changing only the camera contrast threshold $C \in [0.075, 0.30]$ turns an identical 3D push into sparse contours or dense event clouds. \emph{Center:} When rolling out candidate plans from physical state $z_{t_0}$ alone under unseen thresholds, \dewm{} keeps action branches (\emph{Continue}, \emph{Hold}) stable while coupled baselines drift ($2.7\times$). \emph{Right:} Active-pixel rate scaling aligns event maps ($\rho_t$), paired cross-threshold disentanglement separates object shape ($\hat{g}_t$) from threshold counts ($\hat{n}^{(B)}$), and unseen 1600~Hz drift falls by $63\%$.}
    \label{fig:overview}
\end{figure}

Action-conditioned world models enable robotic planning by predicting how physical scenes evolve from recent observations and candidate control sequences \cite{ha2018world,finn2017deep,hafner2019learning,hafner2020dream,hafner2025mastering,wu2023daydreamer}. For rapid, contact-rich manipulation, event cameras are particularly attractive: each pixel asynchronously triggers events whenever local log-intensity changes by $\pm C$, providing microsecond temporal resolution and over 120~dB dynamic range without motion blur \cite{lichtsteiner2008128,gallego2022event,gehrig2024low}.

However, brightness-change sensing creates an inherent ambiguity (Figure~\ref{fig:overview}). The effective contrast threshold $C$ shifts with ambient lighting, surface reflectance, and camera bias settings \cite{stoffregen2020reducing,rebecq2018esim,hu2021v2e}. Lowering $C$ from $0.30$ to $0.075$ more than doubles total event counts ($0.74$M to $1.60$M) for the exact same 3D robot trajectory. Because faster object motion and higher camera sensitivity both produce more events, standard models trained on raw counts mix physical motion with camera gain.

Existing methods fail in two opposite ways when camera sensitivity changes (Figure~\ref{fig:overview}). Models that reconstruct raw event counts from a single latent state---\textsc{DreamerV3-DR} \cite{hafner2025mastering}, \textsc{SPR} \cite{schwarzer2021data}, \textsc{EST+Voxel} \cite{gehrig2019end,zhu2019unsupervised}, and \textsc{Denoised-MDP} \cite{wang2022denoised}---encode camera sensitivity alongside object motion, causing predicted trajectories to drift at unseen thresholds. Conversely, reconstruction-free contrastive models (\textsc{JEPA+VICReg} \cite{lecun2022path,bardes2022vicreg,assran2023self,bardes2024revisiting}) reduce drift by collapsing toward nearly constant predictions that fail to track moving objects.

A second challenge arises in multi-step prediction. When the robot arm moves near a stationary object, arm motion itself generates dense event activity. Standard $L_2$ rollout objectives conflate arm-induced events with object displacement, causing moving objects to overshoot, stationary objects to drift, and candidate action rankings to invert under threshold shifts \cite{pearl2009causality,baradel2020cophy}. Reliable planning requires distinguishing actions that advance an object toward a target from those that leave it stationary, invariantly across sensor sensitivity levels.

Trained solely from event streams and robot actions, we introduce a paired-threshold benchmark and a disentangled world model comprising four contributions (Figures~\ref{fig:overview}, \ref{fig:arch}):
\begin{enumerate}
    \item \textbf{\eventdata{}:} A manipulation benchmark pairing five contrast thresholds over identical 3D trajectories at 100 and 1600~Hz, together with shared-history counterfactual action branches.
    \item \textbf{Active-Cell Rate Normalization:} Local normalization over active cells rather than the full image plane, removing uniform gain scaling and unifying 100 and 1600~Hz streams.
    \item \textbf{Paired Cross-Threshold Training:} Aligning latent states and object-edge maps across two thresholds keeps trajectory forecasts and linear readouts stable, while cross-view swapped count prediction retains fine motion cues for action comparison and sudden threshold switches.
    \item \textbf{Multi-Scale Displacement and Gated Directional Rollout:} Rolling out from physical state $z_t$ alone with multi-step displacement losses and a displacement-gated direction loss improves moving-object tracking and curbs resting drift.
\end{enumerate}

\section{Problem Formulation and \texorpdfstring{\eventdata}{EventManip}}

\subsection{Event World Modeling Under Changing Thresholds}
Consider a tabletop manipulation scene whose 3D physical state $x_t = (p_t, v_t, q^{\text{obj}}_t)$---comprising object position $p_t \in \mathbb{R}^3$, velocity $v_t \in \mathbb{R}^3$, and scene geometry $q^{\text{obj}}_t$---evolves according to physical dynamics under robot actions $a_t$. True scene dynamics are conditionally independent of contrast threshold $C$ and temporal sampling cadence $\nu$:
\begin{equation}
x_{t+1} = f_{\text{phys}}(x_t, a_t, \xi_t), \qquad x_{t+1} \perp\!\!\!\perp (C, \nu) \mid (x_t, a_t).
\end{equation}
Instead of $x_t$, the model observes an event stream $\mathcal{E}_t = \{(t_k, x_k, y_k, p_k)\}$ captured at an unknown threshold $C \in \mathcal{C}$ and cadence $\nu \in \{100, 1600\}$~Hz. Over each observation interval $[t-\Delta t, t]$, the expected event count in pixel-polarity cell $c=(i,j,p)$ ($p \in \{+1,-1\}$, $[u]_+ = \max(0,u)$) satisfies \cite{lichtsteiner2008128,gallego2022event}:
\begin{equation}
N_{t,c}(C) \approx \frac{1}{C}\int_{t-\Delta t}^{t}\!\int_{\Omega_{i,j}}\! \big[-p\,\nabla_u \log I(u,\tau) \cdot \dot{u}(x_\tau, a_\tau)\big]_+\,du\,d\tau + \eta_{t,c}(C).
\end{equation}
Consequently, raw event counts couple inverse threshold $1/C$ with apparent brightness-edge motion (motion parallel to an intensity edge yields $\nabla_u \log I \cdot \dot{u} = 0$ and produces negligible events \cite{gallego2022event}), alongside sensor noise $\eta_{t,c}(C)$.

We evaluate event world models along four axes: (1)~\textbf{forecasting accuracy} of predicted positions and velocities across moving and stationary intervals; (2)~\textbf{unseen-threshold invariance}, measuring prediction drift at held-out extreme thresholds $C_{\text{unseen}} = \{0.075, 0.30\}$ relative to $C=0.15$; (3)~\textbf{counterfactual action discrimination}, evaluating predictions across \emph{continue}, \emph{hold}, and \emph{release} branches from an identical observation history; and (4)~\textbf{generalization} to unseen trajectories and high-rate 1600~Hz multi-object interactions.

\subsection{The \texorpdfstring{\eventdata}{EventManip} Benchmark}
\begin{figure}[!htbp]
    \centering
    \includegraphics[width=0.95\textwidth]{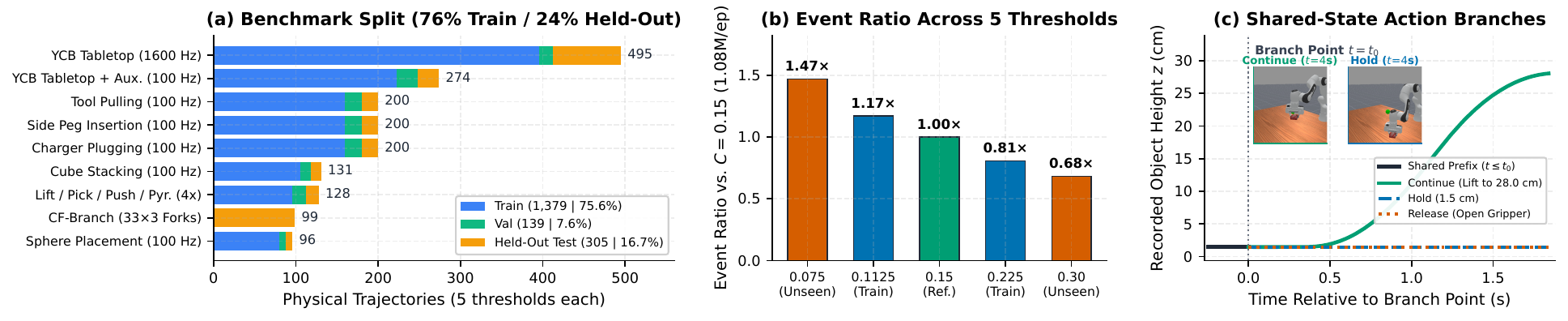}
    \caption{\textbf{Overview of the \eventdata{} Benchmark.} \emph{(a)} Partition across 1,823 manipulation conditions spanning 100~Hz tasks, 24-object 1600~Hz scenes, and held-out \textsc{CF-Branch} forks. \emph{(b)} Total event counts vary sharply across the five thresholds ($1.47\times$ down to $0.68\times$ of nominal). \emph{(c)} Example counterfactual fork at $t_0$ comparing \emph{Continue} against \emph{Hold}.}
    \label{fig:dataset}
\end{figure}

Existing event benchmarks typically record passive driving or handheld tracking without robot control signals \cite{zhu2018multivehicle,gehrig2021dsec,mitrokhin2019ev,burner2022evimo2,wang2024eventvot,kong2025eventfly}; the recent \textsc{REASSEMBLE} dataset \cite{sliwowski2025reassemble} introduces real event-camera recordings for contact-rich robotic assembly, yet fixes hardware camera settings per trajectory, while robotic manipulation and counterfactual physics benchmarks rely on standard RGB frames \cite{james2020rlbench,tao2025maniskill3,baradel2020cophy,yi2020clevrer} (Table~\ref{tab:dataset_comp}). Built on ManiSkill3 and 24 YCB objects \cite{tao2025maniskill3,calli2015ycb}, \eventdata{} introduces three core properties (Figure~\ref{fig:dataset}):
\begin{itemize}
    \item \textbf{Five Paired Contrast Thresholds:} Each 3D trajectory is rendered across five contrast thresholds ($C \in \{0.075, 0.1125, 0.15, 0.225, 0.30\}$), varying sensor sensitivity while holding physical motion identical.
    \item \textbf{Shared-History Counterfactual Branches (\textsc{CF-Branch}):} Across 33 scenes sharing an identical observation prefix up to $t_0$, trajectories branch into \emph{continue}, \emph{hold}, and \emph{release}, directly evaluating action-conditioned outcome discrimination.
    \item \textbf{Dual 100~Hz and 1600~Hz Cadences:} The benchmark spans 11 tabletop tasks at 100~Hz alongside high-rate 1600~Hz collisions over 24 YCB objects, evaluating generalization across temporal cadences and object geometries.
\end{itemize}
\eventdata{} contains 1,823 manipulation conditions (1,757 trajectories, 9,115 streams) partitioned by disjoint trajectories: 75.6\% for training on intermediate thresholds $C_{\text{train}} = \{0.1125, 0.15, 0.225\}$ and 24.4\% held out for validation, unseen-trajectory testing (\textsc{100Hz-Test}), 1600~Hz object-group evaluation, and \textsc{CF-Branch}, while extreme thresholds $C_{\text{unseen}}=\{0.075, 0.30\}$ are excluded from training. Each manipulation episode pairs identical 3D arm--object motion across all five sensitivities ($0.075$ to $0.30$), and each \textsc{CF-Branch} episode shares an identical prefix up to $t_0$ before diverging into continued execution, static holding, or gripper release. The dataset and evaluation suite will be released upon publication (Appendix~B).

\begin{table}[!htbp]
\centering
\caption{\textbf{Comparison of Event-Vision, Manipulation, and Counterfactual Benchmarks.}}
\label{tab:dataset_comp}
\renewcommand{\arraystretch}{1.05}
\resizebox{\textwidth}{!}{%
\begin{tabular}{@{}lccccc@{}}
\toprule
Benchmark & Act. & 5-Thresh. & Dual Cad. & Action Branch & Streams \\
\midrule
MVSEC~\blcite{zhu2018multivehicle}{RA-L 2018} & -- & -- & -- & -- & $<$100 \\
DSEC~\blcite{gehrig2021dsec}{RA-L 2021} & -- & -- & -- & -- & $\sim$100 \\
EV-IMO / EVIMO2~\blcitetwo{mitrokhin2019ev}{IROS 2019}{burner2022evimo2}{arXiv 2022} & -- & -- & -- & -- & $\sim$300+ \\
EventVOT~\blcite{wang2024eventvot}{CVPR 2024} & -- & -- & -- & -- & $\sim$1,141 \\
EXPo / EventFly~\blcite{kong2025eventfly}{CVPR 2025} & -- & -- & -- & -- & $\sim$1,000+ \\
REASSEMBLE~\blcite{sliwowski2025reassemble}{RSS 2025} & \checkmark{} (real) & -- & -- & -- & 4,551 demos \\
CoPhy~\blcite{baradel2020cophy}{ICLR 2020} & -- & -- & -- & \checkmark{} (RGB) & -- \\
CLEVRER~\blcite{yi2020clevrer}{ICLR 2020} & -- & -- & -- & \checkmark{} (RGB) & -- \\
RLBench~\blcite{james2020rlbench}{RA-L 2020} & \checkmark{} & -- & -- & -- & -- \\
ManiSkill3-RGB~\blcite{tao2025maniskill3}{RSS 2025} & \checkmark{} & -- & -- & -- & -- \\
\textbf{\eventdata{} (Ours)} & \checkmark{} & \checkmark{} (5$\times$) & \checkmark{} (100/1600Hz) & \checkmark{} (33$\times$3) & \textbf{9,115} \\
\bottomrule
\end{tabular}%
}
\end{table}

\section{Method: Disentangled Event World Model (\texorpdfstring{\dewm{}}{DEWM})}
\label{sec:method}

\begin{figure}[!htbp]
    \centering
    \includegraphics[width=0.95\textwidth]{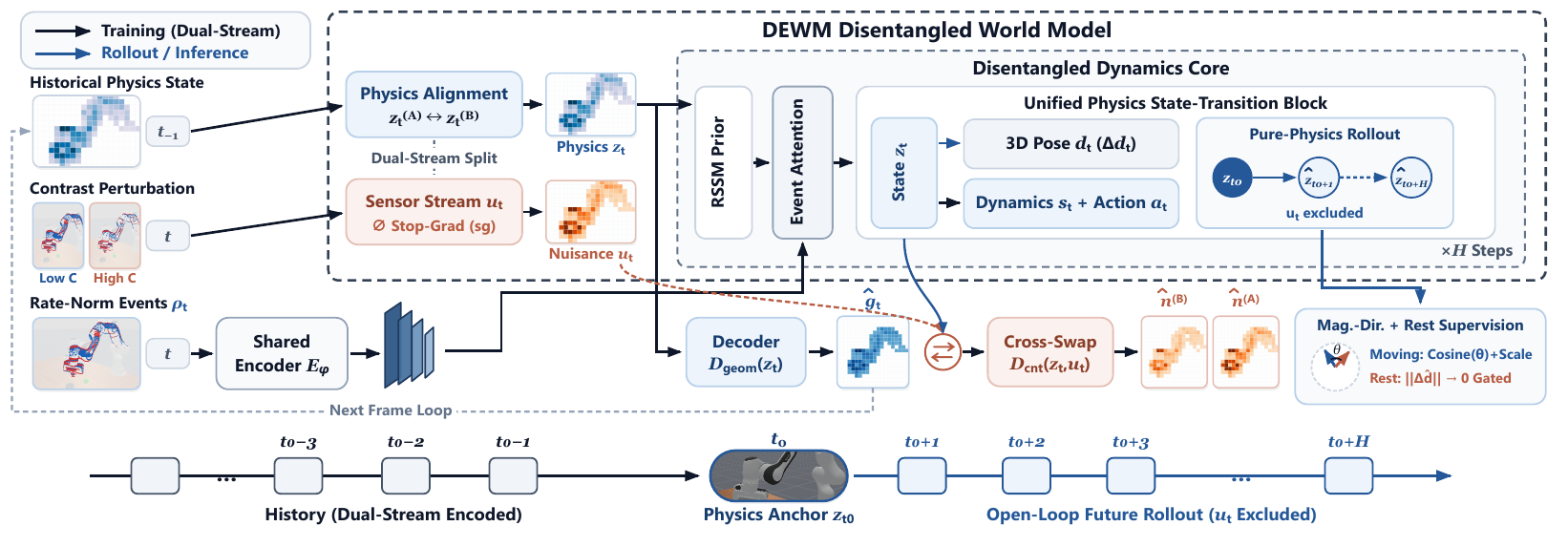}
    \caption{\textbf{System Architecture of \dewm{}.} During \textbf{Training}, rate-normalized paired streams enter shared encoder $E_\phi$ and factorize into an aligned physical state $z_t=(d_t,s_t)$ and a sensor factor $u_t$, supervised by edge-density decoder $D_{\mathrm{geom}}(z_t)$ and cross-swapped count decoder $D_{\mathrm{cnt}}(z_t, u_t)$. During \textbf{Rollout / Inference}, future predictions evolve open-loop from physical state $z_{t_0}$ alone ($u_t$ excluded).}
    \label{fig:arch}
\end{figure}

\begin{figure}[!htbp]
    \centering
    \includegraphics[width=0.92\textwidth]{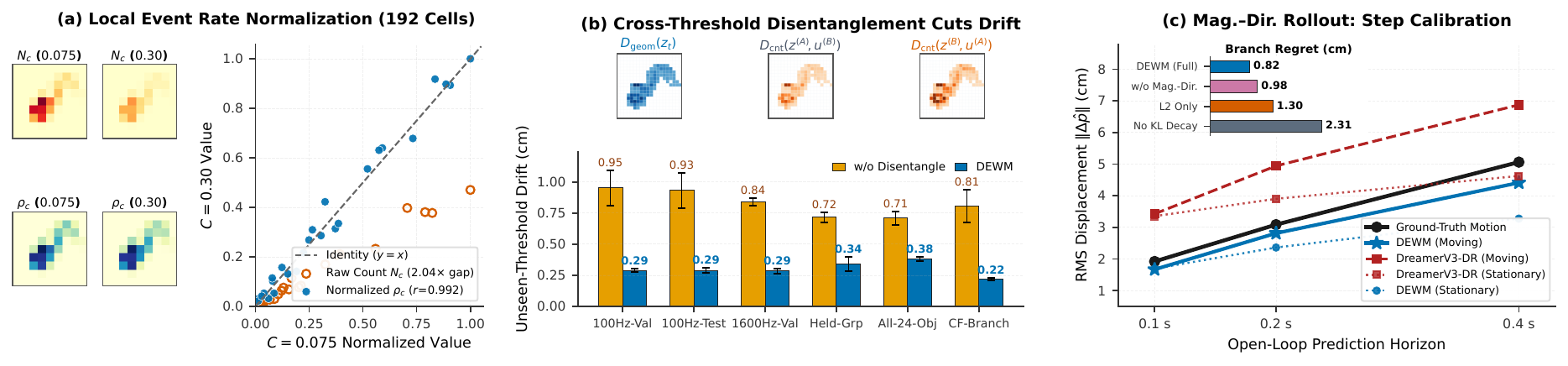}
    \caption{\textbf{Mechanism Verification.} \emph{(a)} Active-cell rate normalization aligns $2.04\times$ raw cross-threshold count variations across spatial cells. \emph{(b)} Cross-threshold disentanglement reduces unseen-threshold drift by half across all six evaluation suites. \emph{(c)} Over 0.1--0.4~s rollouts, \dewm{} accurately tracks physical object displacement ($1.92\to 3.09\to 5.06$~cm) without overshooting.}
    \label{fig:mech}
\end{figure}

\dewm{} starts from a simple physical observation: changing camera sensitivity alters how densely events fire, not how objects move, so predicted trajectories and linear 3D readouts should remain consistent across thresholds. Building on a recurrent latent world model (RSSM \cite{hafner2025mastering}), \dewm{} separates each observation into a dynamics state $z_t = (d_t, s_t)$ and a compact sensor factor $u_t$ (Figures~\ref{fig:arch}--\ref{fig:mech}). Training uses only event streams and robot actions; during forecasting and planning, $u_t$ is omitted so future trajectories evolve exclusively within $z_t$.

\subsection{Active-Cell Event Rate Normalization}
In tabletop manipulation, large background regions emit no events, and the size of this inactive area shifts with camera viewpoint and object size; full-frame mean normalization therefore distorts object rates. Instead, at each step $t$, we normalize only over \emph{active} cells $\mathcal{A}_t = \{c : N_{t,c} > 0\}$, using active mean $\bar{N}_t = \frac{1}{|\mathcal{A}_t|}\sum_{c\in\mathcal{A}_t} N_{t,c}$ and normalized spatial map $p_t$. Combining the log-relative rate with per-cell spatial and temporal moments gives:
\begin{equation}
\begin{aligned}
\rho_{t,c} &= \log\!\left(1 + \frac{N_{t,c}}{\bar{N}_t + \epsilon}\right), \\
\phi^{\text{surf}}_{t,c} &= \left[\rho_{t,c},\; \mu^{\Delta x}_{t,c},\; \mu^{\Delta y}_{t,c},\; \hat{\mu}^t_{t,c},\; \hat{\sigma}^t_{t,c}\right].
\end{aligned}
\end{equation}
We further incorporate a square-root density map $\sqrt{p_t + \epsilon}$ to prevent high-rate arm motion from obscuring fainter contours on smaller manipulated objects.

\noindent\textbf{Proposition 1 (Gain Invariance on Fixed Active Cells).}
\emph{If a threshold change scales every active cell by a uniform positive factor $N_{t,c}(C) = \alpha(C)\tilde{N}_{t,c}$ ($\alpha(C) > 0$) over an unchanged active support $\mathcal{A}_t$, then both $\rho_{t,c}(C)$ and $p_t(C)$ are independent of $\alpha(C)$ as $\epsilon \to 0$.}

Combined with temporal event encoding, this normalization places 100~Hz and 1600~Hz streams onto a unified cadence (Appendix~A) and aligns $2.04\times$ raw rate swings across thresholds (Figure~\ref{fig:mech}a). At high thresholds, faint object edges fall below the triggering level and disappear from the active set; paired latent training resolves these non-uniform changes.

\subsection{Disentangling Physical Motion from Camera Sensitivity}
From a single unlabeled event stream, an unsupervised model cannot tell faster object motion from higher camera gain because both raise event counts together \cite{locatello2019challenging}. During training, \dewm{} receives paired views $(A, B)$ of the same motion recorded at two different thresholds and encodes each view into a dynamics state $z_t$ and a sensor factor $u_t$.

Beyond the base dynamics loss $\mathcal{L}_{\text{rssm}}$, \dewm{} adds three objective terms ($\mathcal{L}_{\text{DEWM}} = \mathcal{L}_{\text{rssm}} + \mathcal{L}_{\text{inv}} + \mathcal{L}_{\text{obs}} + \mathcal{L}_{\text{roll}}$; Figure~\ref{fig:mech}b):
\begin{enumerate}
    \item \textbf{Cross-View State Alignment and Shared Edge Maps ($\mathcal{L}_{\text{inv}} + w_g\mathcal{L}_{\text{geom}}$):} To keep forecasts and linear 3D readouts consistent across thresholds, we force both views of the same motion to match in continuous state $d_t$, discrete state $q_t$, and one-step transitions $\mathcal{L}_{\text{dyn-inv}} = \sum_h \|F_\theta(z_h^{(A)},a_h) - F_\theta(z_h^{(B)},a_h)\|_2^2$ ($z_h \equiv z_{t_0+h-1}$), while a companion edge decoder $D_{\text{geom}}(z_t) \to \hat{\mathbf{g}}_t$ predicts the two-view averaged object contour map. Contrastive separation across distinct trajectories \cite{oord2018representation} and discrete entropy regularization prevent constant collapse:
    \begin{equation}
    \mathcal{L}_{\text{info}} = \max\!\big(0, H_{\text{sym}}(q_t^{(A)}, q_t^{(B)}) - \tau_H\big) + w_u \text{KL}(\bar{q}_t \,\|\, \mathcal{U}).
    \end{equation}
    \item \textbf{Cross-View Swapped Count Decoding ($\mathcal{L}_{\text{swap}}$):} Alongside alignment, predicting event counts preserves fine motion cues needed to compare candidate actions, stabilize real-camera features, and handle sudden threshold switches. Conditioned count decoder \cite{perez2018film} $D_{\text{cnt}}$ predicts view $B$'s event counts $\mathbf{n}_t^{(B)}$ from view $A$'s physical state $z_t^{(A)}$ and view $B$'s sensor factor $u_t^{(B)}$ (and symmetrically for view $A$, with $\mathcal{L}_{\text{obs}} = w_{\text{swap}}\mathcal{L}_{\text{swap}} + w_g\mathcal{L}_{\text{geom}}$):
    \begin{equation}
    \label{eq:swap}
    \begin{aligned}
    \mathcal{L}_{\text{swap}} &= \mathcal{L}_{\text{rec}}\big(D_{\text{cnt}}(z_t^{(A)}, u_t^{(B)}),\, \mathbf{n}_t^{(B)}\big) \\
    &\quad + \mathcal{L}_{\text{rec}}\big(D_{\text{cnt}}(z_t^{(B)}, u_t^{(A)}),\, \mathbf{n}_t^{(A)}\big).
    \end{aligned}
    \end{equation}
    When $u_t^{(B)}$ is sufficient for $C_B$ (or under independent pairing $C_A \perp\!\!\!\perp C_B$), encoding $C_A$ in $z_t^{(A)}$ yields no gain for predicting $\mathbf{n}_t^{(B)}$; under distinct-threshold pairing ($C_A \neq C_B$), swapping blocks direct same-view gain leakage while cross-view alignment suppresses pairing correlation.
\end{enumerate}

\noindent\textbf{Proposition 2 (Threshold-Invariant Optima and Swapped Decoding).}
\emph{Let paired views $(A, B)$ share physical state $x_t$ at thresholds $(C_A, C_B)$, with $\mathbf{n}_t^{(B)} \perp\!\!\!\perp C_A \mid (x_t, C_B)$ and sensitivity representation $u_t$. (i)~Without $u_t$, any threshold-invariant $z_t = f(x_t)$ incurs strictly positive excess risk whenever $\mathbb{E}[\mathbf{n}_t \mid x_t, C]$ varies with $C$. (ii)~Whenever $u_t$ is conditionally sufficient for $C$ given $x_t$, every threshold-invariant sufficient state $z_t = f(x_t)$ satisfying $\mathbb{E}[\mathbf{n}_t \mid f(x_t), C] = \mathbb{E}[\mathbf{n}_t \mid x_t, C]$ achieves the Bayes optimum of both same-view and swapped count losses under any pairing distribution (including $C_A \neq C_B$). (iii)~For approximate $u_t$, independent pairing ($C_A \perp\!\!\!\perp C_B$) eliminates all benefit of encoding $C_A$ in $z_t^{(A)}$ for $\mathcal{L}_{\text{swap}}$; under finite-set distinct pairing ($C_A \neq C_B$), swapping removes direct same-view gain leakage, while cross-view alignment $\mathcal{L}_{\text{inv}}$ and shared edge decoding jointly enforce threshold invariance without collapse (proof in Appendix~D).}

Together, these losses divide roles clearly: $u_t$ absorbs camera-driven rate changes, cross-view alignment and shared edge prediction keep trajectory rollouts and linear 3D readouts consistent across thresholds, and swapped count decoding preserves fine motion details for action comparison without same-view gain leakage.

\subsection{Multi-Scale Displacement and Gated Directional Rollout (\texorpdfstring{$\mathcal{L}_{\text{roll}}$}{L\_roll})}
\label{sec:rollout}
Standard $L_2$ multi-step rollout objectives are distorted by high-rate robot-arm events: moving objects overshoot true displacement by $1.26$--$1.44\times$ with noisy headings, while stationary objects exhibit spurious drift (Figure~\ref{fig:mech}c).

When unrolling open-loop from $z_{t_0}$ without $u_t$, \dewm{} supervises future states uniformly across horizons ($\gamma_h = 1$) toward the two-view average target $\bar{z}_{t_0+h} = \frac{1}{2}(z^{(A)}_{t_0+h} + z^{(B)}_{t_0+h})$. Beyond single-step state matching, $\mathcal{L}_{\text{roll}}$ adds squared-$L_2$ vector displacement losses on cumulative change $\Delta_{\text{cum}} d$ and multi-step increments $\Delta_s d_t = d_t - d_{t-s}$---which jointly supervise displacement scale and direction---together with an explicit $\tanh$-gated cosine alignment term $\mathcal{L}_{\cos}$ (denoted Mag.--Dir.\ in ablations):
\begin{equation}
\begin{aligned}
\mathcal{L}_{\text{roll}} = \sum_{h} \gamma_h \Big[\! & \lambda_k \text{KL}(\bar{q}_{t_0+h} \,\|\, \hat{p}_{t_0+h}) + \tilde{\lambda}_d \|\hat{d}_{t_0+h}-\bar{d}_{t_0+h}\|_2^2 + \tilde{\lambda}_{\text{cum}} \|\Delta_{\text{cum}} \hat{d}-\Delta_{\text{cum}} \bar{d}\|_2^2 \\
& + \lambda_{\cos}\mathcal{L}_{\cos} + \tilde{\lambda}_{\Delta} \tfrac{1}{2}\!\sum_{s \in \{10, 20\}} \|\Delta_s \hat{d}_{t_0+h}-\Delta_s \bar{d}_{t_0+h}\|_2^2 \Big],
\end{aligned}
\end{equation}
\begin{equation}
\mathcal{L}_{\cos} = \alpha_{\text{cum}} \tanh\!\left(\tfrac{\|\Delta_{\text{cum}} \bar{d}\|}{\sigma_{\text{cum}}}\right)\!\big(1-\cos(\Delta_{\text{cum}} \hat{d}, \Delta_{\text{cum}} \bar{d})\big) + \alpha_{20} \tanh\!\left(\tfrac{\|\Delta_{20} \bar{d}\|}{\sigma_{\Delta}}\right)\!\big(1-\cos(\Delta_{20} \hat{d}, \Delta_{20} \bar{d})\big).
\end{equation}
The extra $\mathcal{L}_{\cos}$ term sharpens movement direction when the scene changes noticeably, while its $\tanh(\|\Delta \bar{d}\|/\sigma)$ gate scales down directional gradients whenever latent motion $\|\Delta \bar{d}\|$ is small. Together, multi-scale displacement matching and gated direction alignment keep moving trajectories accurate while curbing stationary drift (Appendix~D).

\section{Experiments}

We compare \dewm{} against seven strong baselines spanning four paradigms: standard latent world models (\textbf{\textsc{DreamerV3-DR}} \cite{hafner2025mastering}), predictive representation models (\textbf{\textsc{SPR}} \cite{schwarzer2021data}), specialized event-camera architectures (\textbf{\textsc{EST+Voxel}} \cite{gehrig2019end,zhu2019unsupervised,lagorce2017hots}, \textbf{\textsc{Event-SSM}} \cite{zubic2024state}, \textbf{\textsc{SAST}} \cite{peng2024sast}), single-view denoising (\textbf{\textsc{Denoised-MDP}} \cite{wang2022denoised}), and reconstruction-free contrastive prediction (\textbf{\textsc{JEPA+VICReg}} \cite{lecun2022path,bardes2022vicreg}). All models share the same training data, model capacity, and training budget (Appendix~A). Detailed per-task breakdowns, design ablations, and bootstrap confidence intervals appear in Appendices~C--F.

\subsection{Forecasting Accuracy Under Unseen Camera Thresholds}
\label{sec:main_forecast}
\begin{figure}[!htbp]
    \centering
    \includegraphics[width=0.92\textwidth]{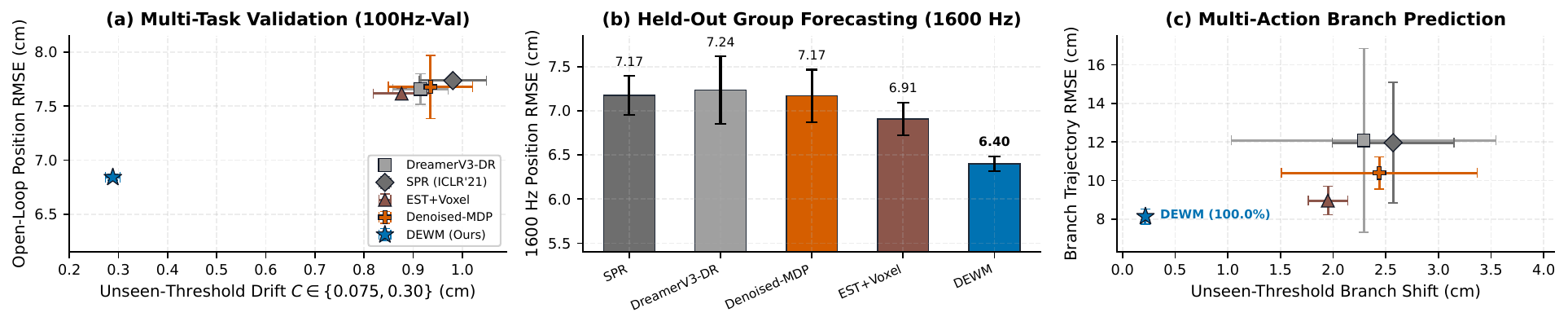}
    \caption{\textbf{Prediction Accuracy vs.\ Unseen-Threshold Drift.} \dewm{} leads on \emph{(a)} multi-rate \textsc{100Hz-Val}, \emph{(b)} held-out-group 1600~Hz forecasting (7\%--12\% lower RMSE), and \emph{(c)} \textsc{CF-Branch} trajectory error (\textbf{8.15~cm}) and shift (\textbf{0.22~cm}).}
    \label{fig:pareto}
\end{figure}

\begin{figure}[!htbp]
    \centering
    \includegraphics[width=0.92\textwidth]{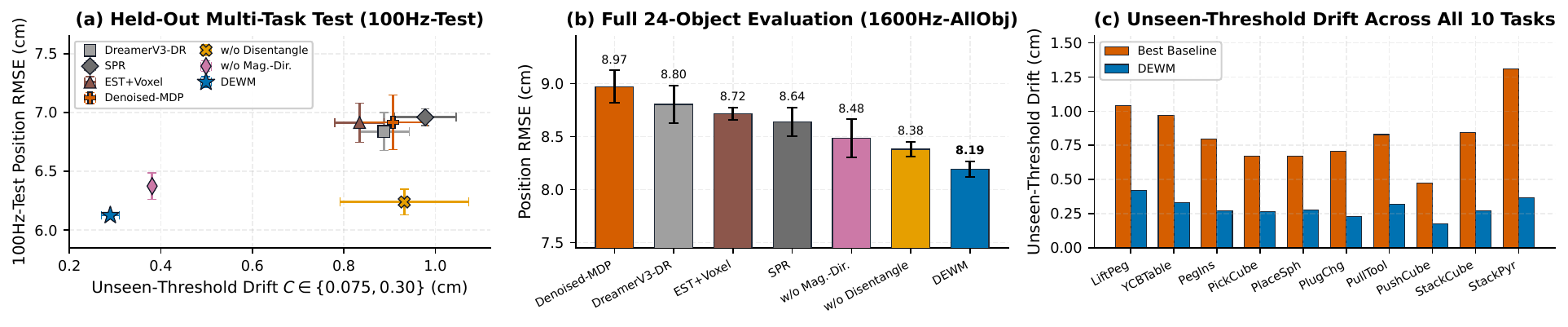}
    \caption{\textbf{Held-Out Generalization on \textsc{100Hz-Test} and \textsc{1600Hz-AllObj}.} \emph{(a)} \dewm{} achieves low error and low drift on unseen test trajectories. \emph{(b)} Across 24 YCB objects at 1600~Hz, \dewm{} reaches \textbf{8.19~cm} RMSE and halves drift. \emph{(c)} Unseen-threshold drift drops 2.1--3.7$\times$ across all 10 tasks.}
    \label{fig:gen}
\end{figure}

Tables~\ref{tab:unified_3seed}--\ref{tab:blind_test94} and Figures~\ref{fig:pareto}--\ref{fig:gen} report trajectory errors on 100~Hz validation, held-out \textsc{100Hz-Test}, and 1600~Hz validation. All single-state count-reconstructing baselines---including \textsc{Event-SSM}, \textsc{SAST}, and \textsc{Denoised-MDP}---exhibit $0.66$--$0.98$~cm drift at unseen extreme thresholds ($C \in \{0.075, 0.30\}$). Omitting observation reconstruction (\textsc{JEPA+VICReg}) yields $0.04$~cm drift solely through constant-state collapse, resulting in the highest trajectory error ($10.40$~cm validation, $9.55$~cm test).

By isolating camera sensitivity in $u_t$ and predicting dynamics strictly within $z_t$, \dewm{} achieves the lowest position error on \textsc{100Hz-Val} (\textbf{6.84~cm}) and \textsc{100Hz-Test} (\textbf{6.13~cm}) while reducing unseen-threshold drift to \textbf{0.29~cm} (2.3--3.4$\times$ lower). Across all 10 held-out manipulation tasks, unseen-threshold drift decreases by 2.1--3.7$\times$ (Tables~\ref{tab:blind_test94_pertask} and~\ref{tab:paired_cis} in Appendix~C).

\begin{table}[!htbp]
\centering
\caption{\textbf{Multi-Task 100~Hz \& 1600~Hz Validation (\textsc{100Hz-Val} \& \textsc{1600Hz-Val}, Mean $\pm$ SD).} \dewm{} lowers position, speed, moving, stationary, and unseen-threshold drift errors across all baselines.}
\label{tab:unified_3seed}
\renewcommand{\arraystretch}{1.05}
\resizebox{\textwidth}{!}{%
\begin{tabular}{@{}lcccccc@{}}
\toprule
Method & \textsc{100Hz-Val} Pos $\downarrow$ & Vel (cm/s) $\downarrow$ & Unseen-$C$ Drift $\downarrow$ & 0.4s Mov / Stat $\downarrow$ & \textsc{1600Hz-Val} Pos / Vel $\downarrow$ & \textsc{1600Hz-Val} Drift $\downarrow$ \\
\midrule
\textsc{DreamerV3-DR}~\blcite{hafner2025mastering}{Nature 2025} & 7.66 $\pm$ 0.14 & 6.33 $\pm$ 0.03 & 0.91 $\pm$ 0.06 & 6.89 / 8.65 & 7.00 / 5.05 & 0.79 $\pm$ 0.04 \\
\textsc{SPR}~\blcite{schwarzer2021data}{ICLR 2021} & 7.74 $\pm$ 0.04 & 6.30 $\pm$ 0.09 & 0.98 $\pm$ 0.07 & 7.20 / 8.72 & 6.85 / 5.05 & 0.71 $\pm$ 0.09 \\
\textsc{EST+Voxel}~\blcitetwo{gehrig2019end}{ICCV 2019}{zhu2019unsupervised}{CVPR 2019} & 7.62 $\pm$ 0.05 & 6.30 $\pm$ 0.06 & 0.88 $\pm$ 0.06 & 6.79 / 8.62 & 6.80 / 5.14 & 0.73 $\pm$ 0.01 \\
\textsc{Event-SSM}~\blcite{zubic2024state}{CVPR 2024} & 7.69 & 6.54 & 0.92 & 7.07 / 8.62 & 7.59 / 4.89 & 0.83 \\
\textsc{SAST}~\blcite{peng2024sast}{CVPR 2024} & 7.67 & 6.14 & 0.67 & 7.47 / 8.44 & 7.22 / 5.23 & 0.68 \\
\textsc{Denoised-MDP}~\blcite{wang2022denoised}{ICML 2022} & 7.68 $\pm$ 0.29 & 6.52 $\pm$ 0.08 & 0.94 $\pm$ 0.09 & 6.97 / 8.82 & 7.06 / 5.10 & 0.79 $\pm$ 0.09 \\
\textsc{JEPA+VICReg}$^\dagger$~\blcitetwo{assran2023self}{CVPR 2023}{bardes2022vicreg}{ICLR 2022} & 10.40 \emph{(coll.)} & 6.91 & 0.04 \emph{(triv.)} & 11.49 / 10.64 & 8.24 / 5.54 & 0.03 \emph{(triv.)} \\
\midrule
\textbf{\dewm{}} & \textbf{6.84 $\pm$ 0.03} & \textbf{5.59 $\pm$ 0.02} & \textbf{0.29 $\pm$ 0.01} & \textbf{4.61 / 7.50} & \textbf{6.50 / 4.70} & \textbf{0.29 $\pm$ 0.02} \\
\midrule
\emph{w/o} Disentangle & 6.97 $\pm$ 0.15 & 5.50 $\pm$ 0.11 & 0.95 $\pm$ 0.14 & 5.08 / 7.59 & 6.49 / 4.71 & 0.84 $\pm$ 0.03 \\
\emph{w/o} Mag.--Dir. & 7.01 $\pm$ 0.08 & 5.95 $\pm$ 0.03 & 0.38 $\pm$ 0.01 & 5.73 / 7.72 & 6.60 / 4.83 & 0.43 $\pm$ 0.03 \\
\bottomrule
\end{tabular}%
}
\vspace{2pt}\parbox{\textwidth}{\raggedright\footnotesize $^\dagger$Constant latent collapse.}
\end{table}

\begin{table}[!htbp]
\centering
\caption{\textbf{Held-Out \textsc{100Hz-Test} Results (Mean $\pm$ SD).} Detailed confidence intervals appear in Table~\ref{tab:paired_cis} (Appendix~C).}
\label{tab:blind_test94}
\renewcommand{\arraystretch}{1.05}
{\small
\begin{tabular}{@{}lcccc@{}}
\toprule
Method (\textsc{100Hz-Test}) & Pos (cm) $\downarrow$ & Vel (cm/s) $\downarrow$ & Unseen-$C$ Drift $\downarrow$ & 0.4s Mov / Stat $\downarrow$ \\
\midrule
\textsc{DreamerV3-DR}~\blcite{hafner2025mastering}{Nature 2025} & 6.84 $\pm$ 0.16 & 6.46 $\pm$ 0.08 & 0.89 $\pm$ 0.05 & 6.04 / 7.68 \\
\textsc{SPR}~\blcite{schwarzer2021data}{ICLR 2021} & 6.96 $\pm$ 0.07 & 6.46 $\pm$ 0.18 & 0.98 $\pm$ 0.07 & 6.48 / 7.82 \\
\textsc{EST+Voxel}~\blcite{gehrig2019end}{ICCV 2019} & 6.91 $\pm$ 0.17 & 6.24 $\pm$ 0.03 & 0.83 $\pm$ 0.05 & 6.02 / 7.78 \\
\textsc{Event-SSM}~\blcite{zubic2024state}{CVPR 2024} & 6.97 & 6.42 & 0.90 & 6.28 / 7.79 \\
\textsc{SAST}~\blcite{peng2024sast}{CVPR 2024} & 6.76 & 6.07 & 0.66 & 5.52 / 7.57 \\
\textsc{Denoised-MDP}~\blcite{wang2022denoised}{ICML 2022} & 6.92 $\pm$ 0.23 & 6.55 $\pm$ 0.09 & 0.91 $\pm$ 0.08 & 5.54 / 7.94 \\
\textsc{JEPA+VICReg}~\blcite{assran2023self}{CVPR 2023} & 9.55 \emph{(coll.)} & 6.94 & 0.04 \emph{(triv.)} & 10.21 / 9.95 \\
\midrule
\textbf{\dewm{}} & \textbf{6.13 $\pm$ 0.01} & 5.74 $\pm$ 0.06 & \textbf{0.29 $\pm$ 0.02} & \textbf{3.83 / 6.64} \\
\midrule
\emph{w/o} Disentangle & 6.24 $\pm$ 0.11 & \textbf{5.56 $\pm$ 0.12} & 0.93 $\pm$ 0.14 & 4.15 / 6.70 \\
\emph{w/o} Mag.--Dir. & 6.37 $\pm$ 0.11 & 5.94 $\pm$ 0.06 & 0.38 $\pm$ 0.01 & 4.95 / 6.96 \\
\bottomrule
\end{tabular}
}
\end{table}

\subsection{Counterfactual Action Comparison}
\label{sec:cf_forks}
On \textsc{CF-Branch} (Table~\ref{tab:forks_3seed}, Figure~\ref{fig:pareto}c), each test episode shares an identical observation history up to $t_0$ before branching into three candidate actions: \emph{continue}, \emph{hold}, and \emph{release}. Coupled baselines frequently misinterpret minor gripper jitter during \emph{hold} as forward motion, inducing 1.23--2.57~cm cross-threshold branch shift and inverting optimal action selection in up to 30\% of episodes.

Across all learned models (Table~\ref{tab:forks_3seed}), \dewm{} attains the lowest branch trajectory error (\textbf{8.15~cm}), the smallest cross-threshold shift (\textbf{0.22~cm}, 5--11$\times$ lower than coupled baselines), the lowest 0.8~s three-way decision regret (\textbf{0.21~cm} for lift height and \textbf{0.13~cm} for goal distance), and \textbf{100.0\%} \emph{continue}--\emph{release} ranking accuracy. Isolating sensor sensitivity from physical dynamics preserves consistent action evaluation across wide variations in contrast threshold (extended analyses in Appendix~D).

\begin{table}[!htbp]
\centering
\caption{\textbf{Same-History Action Branch Prediction (\textsc{CF-Branch}).} Three-way decision regret over \{\emph{continue, hold, release}\}, binary \emph{continue}--\emph{release} ranking, and cross-threshold stability across all five thresholds (Appendix~D).}
\label{tab:forks_3seed}
\renewcommand{\arraystretch}{1.05}
\resizebox{\textwidth}{!}{%
\begin{tabular}{@{}lcccccc@{}}
\toprule
Method & Branch RMSE & Height Regret @0.8/1.2s & Goal Regret @0.8/1.2s & Cont./Rel.\ Rank (@0.8s) & Cross-$C$ Consist. & Branch Shift \\
\midrule
\textsc{DreamerV3-DR}~\blcite{hafner2025mastering}{Nature 2025} & 12.09 $\pm$ 4.76 & 2.14 / 2.59 & 3.96 / 4.70 & 83.7\% / 70.4\% & 85.0\% & 2.29 $\pm$ 1.26 \\
\textsc{SPR}~\blcite{schwarzer2021data}{ICLR 2021} & 11.97 $\pm$ 3.13 & 1.83 / 3.14 & 2.30 / 3.52 & 87.3\% / 85.1\% & 82.1\% & 2.57 $\pm$ 0.58 \\
\textsc{EST+Voxel}~\blcitetwo{gehrig2019end}{ICCV 2019}{zhu2019unsupervised}{CVPR 2019} & 8.97 $\pm$ 0.73 & 2.10 / 2.55 & 2.24 / 3.06 & 83.3\% / 83.7\% & 82.6\% & 1.95 $\pm$ 0.19 \\
\textsc{Event-SSM}~\blcite{zubic2024state}{CVPR 2024} & 8.91 & 3.39 / 4.53 & 2.95 / 5.14 & 82.0\% / 84.0\% & 81.8\% & 1.62 \\
\textsc{SAST}~\blcite{peng2024sast}{CVPR 2024} & 8.50 & 1.11 / 1.35 & 0.14 / \textbf{0.37} & 98.0\% / \textbf{100.0\%} & 88.4\% & 1.23 \\
\textsc{Denoised-MDP}~\blcite{wang2022denoised}{ICML 2022} & 10.40 $\pm$ 0.84 & 3.04 / 4.24 & 1.70 / 3.41 & 87.7\% / 90.7\% & 79.2\% & 2.44 $\pm$ 0.93 \\
\textsc{JEPA+VICReg}~\blcitetwo{assran2023self}{CVPR 2023}{bardes2022vicreg}{ICLR 2022} & 12.29 & 2.46 / 5.81 & 2.67 / 3.88 & 90.0\% / 84.0\% & 96.2\% & 0.16 \emph{(coll.)} \\
\midrule
\textbf{\dewm{}} & \textbf{8.15 $\pm$ 0.40} & \textbf{0.21 / 0.90} & \textbf{0.13} / 1.08 & \textbf{100.0\% / 100.0\%} & \textbf{92.6\%} & \textbf{0.22 $\pm$ 0.01} \\
\bottomrule
\end{tabular}%
}
\end{table}

\subsection{Motion vs.\ Stationary Regimes and High-Rate 1600~Hz Interactions}
\label{sec:regimes_dense}
Decomposing test errors into initial localization and subsequent displacement clarifies each model's physical tracking behavior (Appendices~C--D). Because an event camera generates events only under brightness changes, a stationary object prior to contact provides no direct visual localization cue, yielding a shared $\approx 6.3$~cm initial localization error across single-camera models. Once contact initiates object motion, however, the distinction is pronounced: coupled baselines overshoot true displacement by $1.25$--$1.44\times$, whereas \dewm{} tracks object trajectories accurately---reducing 0.4~s active-motion error to \textbf{3.08~cm} (vs.\ 5.52--6.25~cm across external baselines) and all-horizon active-motion error to \textbf{2.48~cm} (vs.\ 4.43--4.91~cm, a 44\%--51\% reduction). During stationary intervals with nearby arm motion, \dewm{} likewise reduces spurious predicted displacement nearly in half relative to baselines (\textbf{2.56~cm} vs.\ 4.33--4.87~cm).

On high-rate 1600~Hz collisions across 24 YCB objects (Table~\ref{tab:highrate_combined}, Figures~\ref{fig:pareto}b, \ref{fig:gen}b), rapid contact produces dense event activity that amplifies sensitivity shifts. Even in this regime, \dewm{} reduces position error by 7\%--12\% on unseen scene-object configurations (\textsc{1600Hz-HeldGrp}: \textbf{6.40~cm} vs.\ 6.91--7.24~cm), leads across all 24 objects (\textbf{8.19~cm} vs.\ 8.64--8.97~cm), and reduces unseen-threshold drift by more than half.

\begin{table}[!htbp]
\centering
\caption{\textbf{High-Rate 1600~Hz Multi-Object Evaluation (\textsc{1600Hz-HeldGrp} \& \textsc{1600Hz-AllObj}).} Both 1600~Hz suites are trained on 1600~Hz data alone.}
\label{tab:highrate_combined}
\renewcommand{\arraystretch}{1.05}
\resizebox{\textwidth}{!}{%
\begin{tabular}{@{}l|ccc|ccc@{}}
\toprule
& \multicolumn{3}{c|}{\textsc{1600Hz-HeldGrp}} & \multicolumn{3}{c}{\textsc{1600Hz-AllObj} (24 Objects)} \\
Method & Pos (cm) $\downarrow$ & Vel (cm/s) $\downarrow$ & Drift $\downarrow$ & Pos (cm) $\downarrow$ & Vel (cm/s) $\downarrow$ & Drift $\downarrow$ \\
\midrule
\textsc{DreamerV3-DR}~\blcite{hafner2025mastering}{Nature 2025} & 7.24 $\pm$ 0.38 & 5.17 & 0.92 $\pm$ 0.12 & 8.80 $\pm$ 0.18 & 7.52 & 0.95 $\pm$ 0.08 \\
\textsc{SPR}~\blcite{schwarzer2021data}{ICLR 2021} & 7.18 $\pm$ 0.22 & 5.18 & 0.91 $\pm$ 0.06 & 8.64 $\pm$ 0.14 & 7.43 & 0.86 $\pm$ 0.01 \\
\textsc{EST+Voxel}~\blcitetwo{gehrig2019end}{ICCV 2019}{zhu2019unsupervised}{CVPR 2019} & 6.91 $\pm$ 0.19 & 5.22 & 0.82 $\pm$ 0.10 & 8.72 $\pm$ 0.06 & 7.39 & 0.91 $\pm$ 0.02 \\
\textsc{Event-SSM}~\blcite{zubic2024state}{CVPR 2024} & 7.08 & 5.07 & 0.97 & 8.78 & 7.37 & 1.01 \\
\textsc{SAST}~\blcite{peng2024sast}{CVPR 2024} & 6.98 & 5.02 & 0.79 & 8.74 & 7.34 & 0.86 \\
\textsc{Denoised-MDP}~\blcite{wang2022denoised}{ICML 2022} & 7.17 $\pm$ 0.30 & 5.21 & 0.87 $\pm$ 0.07 & 8.97 $\pm$ 0.15 & 7.51 & 1.05 $\pm$ 0.06 \\
\textsc{JEPA+VICReg}~\blcitetwo{assran2023self}{CVPR 2023}{bardes2022vicreg}{ICLR 2022} & 10.57 \emph{(coll.)} & 5.58 & 0.38 \emph{(triv.)} & 10.92 \emph{(coll.)} & 7.90 & 0.22 \emph{(triv.)} \\
\midrule
\textbf{\dewm{}} & \textbf{6.40 $\pm$ 0.08} & 4.83 & \textbf{0.34 $\pm$ 0.06} & \textbf{8.19 $\pm$ 0.07} & \textbf{7.32} & \textbf{0.38 $\pm$ 0.02} \\
\midrule
\emph{w/o} Disentangle & 6.65 $\pm$ 0.18 & \textbf{4.81} & 0.72 $\pm$ 0.04 & 8.38 $\pm$ 0.07 & 7.33 & 0.71 $\pm$ 0.06 \\
\emph{w/o} Mag.--Dir. & 6.57 $\pm$ 0.11 & 4.97 & 0.46 $\pm$ 0.04 & 8.48 $\pm$ 0.18 & 7.40 & 0.50 $\pm$ 0.02 \\
\bottomrule
\end{tabular}%
}
\end{table}

\subsection{Ablation Study}
\label{sec:ablations}
\begin{figure}[!htbp]
    \centering
    \includegraphics[width=0.88\textwidth]{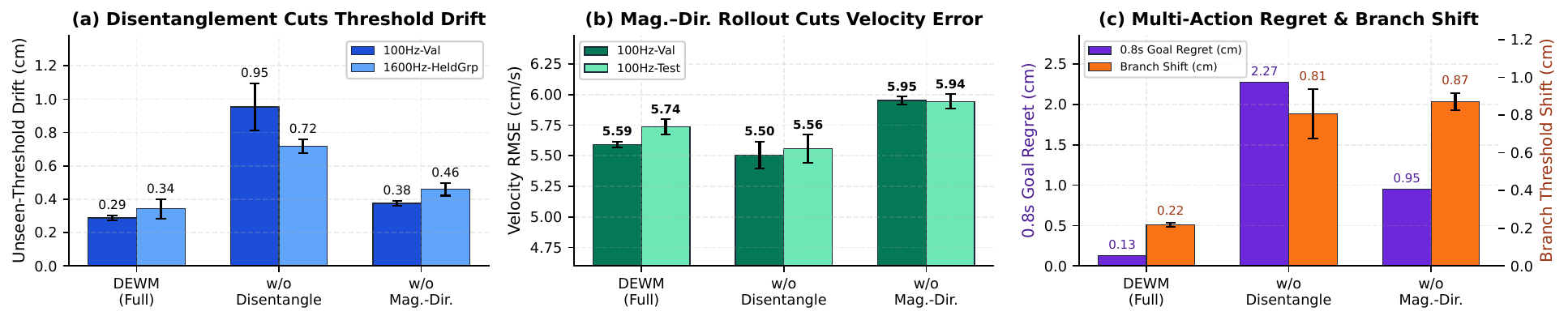}
    \caption{\textbf{Module Ablation Study.} Removing cross-threshold disentanglement increases unseen-threshold drift threefold and markedly elevates goal regret, whereas removing multi-scale displacement and gated directional rollout (\emph{w/o} Mag.--Dir.) degrades velocity accuracy and increases cross-threshold branch shift nearly fourfold.}
    \label{fig:abl}
\end{figure}

Tables~\ref{tab:unified_3seed}, \ref{tab:blind_test94}, \ref{tab:highrate_combined}, and Figure~\ref{fig:abl} isolate the contribution of each architectural component. Removing cross-threshold disentanglement (\emph{w/o} Disentangle) triples unseen-threshold drift ($0.29 \rightarrow 0.93$~cm on test) and increases 0.8~s goal regret from $0.13$ to $2.27$~cm. Removing multi-scale displacement and gated directional rollout (\emph{w/o} Mag.--Dir.) degrades velocity accuracy and nearly quadruples cross-threshold branch shift ($0.22 \rightarrow 0.87$~cm).

Table~\ref{tab:swap_attrib} tests count decoding while holding paired state alignment and edge prediction fixed. Across all three paired variants, unseen-threshold test drift drops from 0.93~cm (\emph{w/o} Disentangle) to 0.28--0.31~cm, confirming that cross-view alignment ($\mathcal{L}_{\text{inv}}$) and edge prediction ($D_{\text{geom}}$) provide the main stability gain across single trajectories and fixed-threshold closed-loop pushing (4.81--5.02~cm terminal distance, 87.8\%--96.1\% success; Table~\ref{tab:app_mpc}). Adding cross-view swapped count decoding $D_{\text{cnt}}(z_A,u_B)$ yields the strongest overall model: compared with \emph{w/o} $D_{\text{cnt}}$, it improves forecasting and moving-object tracking (val 6.84 vs.\ 7.04, test 6.13 vs.\ 6.28, 1600~Hz 6.50 vs.\ 6.67, active motion 3.08 vs.\ 3.37~cm); compared with both controls, it reaches \textbf{100.0/100.0\%} action ranking and the lowest 0.8/1.2~s decision regrets (\textbf{0.21/0.90}, \textbf{0.13/1.08~cm}, whereas Same-View drops to 95.0/94.4\% ranking and 0.88~cm goal regret), reduces real \textsc{EVIMO2} latent shift 8--13$\times$ (Appendix~E), and leads mid-episode threshold switching (Appendix~F).

\begin{table}[!htbp]
\centering
\caption{\textbf{Paired Alignment vs.\ Count-Decoder Variants (cm).} All three variants share identical paired state alignment and shared edge decoding (Appendix~A).}
\label{tab:swap_attrib}
\renewcommand{\arraystretch}{1.05}
\resizebox{\textwidth}{!}{%
\begin{tabular}{@{}l|cc|cc|c|c|cccc@{}}
\toprule
Variant & \multicolumn{2}{c|}{\textsc{100Hz-Val}} & \multicolumn{2}{c|}{\textsc{100Hz-Test}} & \textsc{1600Hz} & 0.4s Mov. & \multicolumn{4}{c}{\textsc{CF-Branch} ($n=33$)} \\
 & Pos & Drift & Pos & Drift & Pos & Error & Branch / Gap & CR Rank (\%) & Height Reg.\ (0.8/1.2s) & Goal Reg.\ (0.8/1.2s) \\
\midrule
\emph{w/o} $D_{\text{cnt}}$ & 7.04 $\pm$ 0.06 & \textbf{0.27 $\pm$ 0.00} & 6.28 $\pm$ 0.09 & \textbf{0.28 $\pm$ 0.01} & 6.67 & 3.37 $\pm$ 0.39 & 8.30 / 10.44 & 100.0 / 98.7 & 0.25 / 1.63 & 0.22 / 1.27 \\
Same-View $D_{\text{cnt}}(z_A,u_A)$ & 6.89 $\pm$ 0.06 & 0.30 $\pm$ 0.04 & 6.14 $\pm$ 0.06 & 0.31 $\pm$ 0.04 & 6.56 & 3.20 $\pm$ 0.14 & 8.59 / 10.69 & 95.0 / 94.4 & \textbf{0.21} / 1.53 & 0.88 / 1.57 \\
\textbf{Cross-View $D_{\text{cnt}}(z_A,u_B)$ (\dewm{})} & \textbf{6.84 $\pm$ 0.03} & 0.29 $\pm$ 0.01 & \textbf{6.13 $\pm$ 0.01} & 0.29 $\pm$ 0.02 & \textbf{6.50} & \textbf{3.08 $\pm$ 0.26} & \textbf{8.15 / 9.95} & \textbf{100.0 / 100.0} & \textbf{0.21 / 0.90} & \textbf{0.13 / 1.08} \\
\bottomrule
\end{tabular}%
}
\end{table}

\subsection{Noisy Streams, Real Cameras, and Closed-Loop Pushing}
\label{sec:controls_summary}
To assess generalization beyond idealized simulated streams, Table~\ref{tab:real_mpc_summary} evaluates sensor noise perturbations, real event-camera recordings, and closed-loop robotic pushing (detailed breakdowns and ablation studies appear in Appendices~E--F):
\begin{itemize}
    \item \textbf{Sensor Noise and Real \textsc{EVIMO2} Streams:} Under combined camera noise perturbations (pixel gain mismatch, refractory dead time, illumination flicker, and event-rate saturation), \dewm{} achieves both the lowest position error (\textbf{6.22~cm}) and low threshold drift (\textbf{0.52~cm}). On real Prophesee Gen3 recordings from \textsc{EVIMO2} \cite{burner2022evimo2}, evaluating robustness to post-capture event thinning and pixel-gain noise, \dewm{} reduces 3D object drift to \textbf{1.33--1.59~cm} (less than half external baselines at 3.02--9.84~cm) and cuts relative latent shift 8--13$\times$ below paired-training ablations (0.25\%--0.35\% vs.\ 2.24\%--3.70\%; Appendix~E).
    \item \textbf{Closed-Loop Control and Dynamic Threshold Shifts:} Within a pure-event closed-loop planner on \textsc{PushCube-v1} across three thresholds ($C \in \{0.075, 0.15, 0.30\}$), \dewm{} attains the closest terminal distance among external baselines (\textbf{4.97~cm}, \textbf{92.2\%} success) and lowers cross-threshold outcome drift by 23\%--27\% (\textbf{3.05} vs.\ 3.97--4.16~cm). Under abrupt mid-episode threshold transitions, \dewm{} cuts jump peaks 5--8$\times$ below baselines and reaches the closest terminal distance (\textbf{3.19~cm} vs.\ 3.39--3.54~cm for paired-training ablations; Appendix~F).
\end{itemize}

\begin{table}[!htbp]
\centering
\caption{\textbf{Camera Noise, Real \textsc{EVIMO2} Drift, and Closed-Loop \textsc{PushCube-v1} Summary (cm).}}
\label{tab:real_mpc_summary}
\renewcommand{\arraystretch}{1.02}
\resizebox{0.96\textwidth}{!}{%
\begin{tabular}{@{}lcccc@{}}
\toprule
Method & Combined Noise (Pos / Drift) $\downarrow$ & \textsc{EVIMO2} (Noise / Thin.) $\downarrow$ & \textsc{PushCube} (Dist.\ / Succ.) & Push Drift $\downarrow$ \\
\midrule
\textsc{DreamerV3-DR} & 7.12 / 1.41 & 5.50 / 6.98 & 6.03 / 82.2\% & 3.97 \\
\textsc{SPR} & 7.38 / 1.51 & 5.10 / 6.47 & 5.55 / 86.7\% & 4.05 \\
\textsc{EST+Voxel} & 7.04 / 1.05 & 7.66 / 9.84 & 5.43 / 91.7\% & 4.16 \\
\textsc{SAST} & 6.94 / 0.92 & 3.02 / 5.31 & 6.42 / 85.0\% & 3.57 \\
\textsc{Denoised-MDP} & 7.22 / 1.44 & 4.42 / 5.41 & 5.53 / 89.4\% & 3.99 \\
\midrule
\textbf{\dewm{}} & \textbf{6.22 / 0.52} & \textbf{1.33 / 1.59} & \textbf{4.97 / 92.2\%} & \textbf{3.05} \\
\bottomrule
\end{tabular}%
}
\end{table}

\section{Related Work}

\textbf{Action-Conditioned World Models.}
Latent world models including PlaNet, the Dreamer family \cite{ha2018world,finn2017deep,hafner2019learning,hafner2020dream,hafner2021mastering,hafner2025mastering}, DayDreamer \cite{wu2023daydreamer}, Masked World Models \cite{seo2023masked}, TD-MPC2 \cite{hansen2022temporal,hansen2024tdmpc2}, IRIS \cite{micheli2023transformers}, and DIAMOND \cite{alonso2024diffusion} learn compact dynamics from images and actions for planning and control. These approaches rely on standard RGB cameras whose photometric response remains stable across scenes. When applied directly to raw event counts, observation reconstruction couples sensor sensitivity into the dynamics state, causing threshold shifts to distort predicted trajectories. \dewm{} builds upon recurrent latent dynamics while keeping open-loop physical state transitions invariant to sensor sensitivity.

\textbf{Self-Supervised and Disentangled Representations.}
Decoder-free self-supervised approaches (\textsc{SPR}, \textsc{BYOL}, \textsc{Barlow Twins}, \textsc{VICReg}, \textsc{CURL}, and \textsc{JEPA}) \cite{schwarzer2021data,grill2020bootstrap,zbontar2021barlow,bardes2022vicreg,oord2018representation,laskin2020curl,lecun2022path,assran2023self,bardes2024revisiting} avoid raw count reconstruction, yet are susceptible to constant-representation collapse under wide event-rate fluctuations. Single-view denoising world models such as \textsc{DBC}, \textsc{TIA}, and \textsc{Denoised-MDP} \cite{zhang2021learning,fu2021learning,wang2022denoised} cannot disambiguate camera gain variations from robot motion using a single stream, as arm movement simultaneously elevates event activity \cite{locatello2019challenging}. Pairing dual-threshold views with cross-view alignment and swapped decoding \cite{perez2018film} provides a direct learning signal for threshold-invariant physical dynamics forecasting.

\textbf{Event-Based Vision and Manipulation Benchmarks.}
Event-based visual representations include time surfaces (\textsc{HOTS}, \textsc{HATS}), voxel grids, \textsc{EST}, \textsc{Event-SSM}, and \textsc{SAST} \cite{lichtsteiner2008128,gallego2022event,lagorce2017hots,sironi2018hats,zhu2019unsupervised,gehrig2019end,messikommer2020event,gehrig2023recurrent,gehrig2024low,zubic2024state,peng2024sast}, alongside pose-conditioned event reconstruction \cite{rebecq2021high,low2024robust} and cross-sensor adaptation \cite{kong2025eventfly}. Existing event datasets---\textsc{MVSEC}, \textsc{DSEC}, \textsc{EV-IMO}/\textsc{EVIMO2}, and \textsc{EventVOT} \cite{zhu2018multivehicle,gehrig2021dsec,mitrokhin2019ev,burner2022evimo2,wang2024eventvot}---primarily target autonomous driving or passive tracking without robotic control, whereas \textsc{REASSEMBLE} \cite{sliwowski2025reassemble} records real assembly under fixed per-episode camera parameters. Standard RGB suites (\textsc{RLBench}, \textsc{ManiSkill3}, \textsc{CoPhy}, \textsc{CLEVRER}) \cite{calli2015ycb,james2020rlbench,tao2025maniskill3,baradel2020cophy,yi2020clevrer} do not vary sensor contrast thresholds. \eventdata{} bridges event perception and world modeling by pairing five thresholds over identical trajectories with shared-history counterfactual branches.

\section{Conclusion and Future Work}
\label{sec:conclusion}

We introduced \textbf{\eventdata} and \textbf{\dewm} to keep event-based world models accurate when camera sensitivity changes. By normalizing event rates over active cells, aligning paired-threshold states and object edges for stable predictions and linear 3D readouts, adding swapped count decoding to sharpen action comparison and threshold-switch recovery, and training open-loop rollouts with multi-scale displacement and direction losses, \dewm{} reduces unseen-threshold drift by 2.3--3.4$\times$ (to \textbf{0.29~cm} on \textsc{100Hz-Test}), lowers action-branch trajectory error to \textbf{8.15~cm} (\textbf{0.22~cm} shift), maintains low drift under thinning and pixel noise on real Prophesee Gen3 \textsc{EVIMO2} recordings (1.33--1.59~cm), and reduces closed-loop pushing drift by 23\%--27\% below baselines (\textbf{92.2\%} success). Together, the benchmark and model show that aligning forward dynamics across thresholds makes predictions substantially more reliable under both sensing shifts and candidate robot actions.

This confounding arises whenever ambient lighting, surface reflectance, or dynamic bias control alters event firing rates in practical perception. Because \dewm{} learns purely from event streams and robot actions without 3D object pose labels, the framework transfers naturally to manipulation under changing workspace lighting. Moreover, \eventdata{} provides a systematic benchmark for evaluating how well event-based world models stay stable across camera thresholds.

\textbf{Future Work.}
Three promising directions follow naturally. First, combining event streams with occasional low-rate intensity frames or multi-view cameras can better localize stationary objects before contact. Second, nonlinear disentanglement losses can further improve stability under extreme lighting changes and abrupt shadows. Third, deploying \dewm{} on physical robotic platforms---with live hardware threshold sweeps involving asynchronous per-pixel triggering and comparator resets, deformable objects, and wrist-mounted event cameras---will extend event world models to real high-speed manipulation in unstructured environments. Keeping forward dynamics stable across sensor-sensitivity changes offers a principled foundation for dependable robotic world models beyond conventional frame-based cameras.

{\small
\bibliographystyle{plainnat}
\bibliography{references}
}

\clearpage
\appendix
\setlength{\floatsep}{8pt plus 2pt minus 2pt}
\setlength{\textfloatsep}{9pt plus 2pt minus 2pt}
\setlength{\intextsep}{8pt plus 2pt minus 2pt}

\section{Experimental Protocol and Objective Formulation}

All evaluated models share an identical recurrent continuous--discrete latent state-space backbone, a 0.60~s observation context, paired two-threshold training samples, and three independent random seeds. Table~\ref{tab:hyperparams} summarizes the conceptual components and training objectives of \dewm{}. World-model training uses exclusively event streams and robot actions; two-view edge-density targets $\hat{\mathbf{g}}_t = \frac{1}{2}(p_t^{(A)} + p_t^{(B)})$ are constructed from intermediate thresholds $C_{\text{train}} = \{0.1125, 0.15, 0.225\}$ while $C_{\text{unseen}} = \{0.075, 0.30\}$ remain strictly held out. Evaluation readouts map learned latent states $[d_t, s_t]$ to 3D physical coordinates via regularized linear regression fitted on $C=0.15$ training states. Metrics average across five contrast thresholds and three forecasting horizons (0.1, 0.2, and 0.4~s), accompanied by trajectory-clustered bootstrap 95\% confidence intervals.

\begin{table}[!htbp]
\centering
\caption{\textbf{Conceptual Architecture and Objective Summary of \dewm{}.}}
\label{tab:hyperparams}
{\footnotesize
\renewcommand{\arraystretch}{0.96}
\setlength{\tabcolsep}{4pt}
\begin{tabular}{@{}p{0.26\textwidth}>{\raggedright\arraybackslash}p{0.70\textwidth}@{}}
\toprule
Component & Formulation \\
\midrule
Latent Dynamics Backbone & Recurrent state-space model with coupled deterministic state $d_t$ and discrete state $s_t$ \\
Active-Cell Input Map & Active-cell log-relative rate $\rho_{t,c}$, spatial-temporal moments $\phi^{\text{surf}}_{t,c}$, and $\sqrt{p_t+\epsilon}$ \\
Temporal Event Encoding & Action-conditioned temporal aggregation aligning 100~Hz and 1600~Hz cadences \\
Sensitivity Factor $u_t$ & Dedicated low-dimensional encoder over global event rate, polarity balance, and cadence statistics \\
1.\ Base Dynamics ($\mathcal{L}_{\text{rssm}}$) & One-step latent transition and posterior--prior KL divergence \\
2.\ Cross-View Alignment \& Edge Maps ($\mathcal{L}_{\text{inv}} + w_g\mathcal{L}_{\text{geom}}$) & Continuous/discrete state alignment, transition alignment $\mathcal{L}_{\text{dyn-inv}}$, shared edge map $D_{\text{geom}}(z_t)$, contrastive separation, and entropy regularization \\
3.\ Swapped Count Decoding ($\mathcal{L}_{\text{swap}}$) & Cross-view swapped count reconstruction $D_{\text{cnt}}(z_t^{(A)}, u_t^{(B)})$ grounding fine-grained motion cues ($\mathcal{L}_{\text{obs}} = w_{\text{swap}}\mathcal{L}_{\text{swap}} + w_g\mathcal{L}_{\text{geom}}$) \\
4.\ Multi-Step Rollout ($\mathcal{L}_{\text{roll}}$) & Uniform horizon weighting ($\gamma_h=1$), multi-scale vector displacement losses ($\Delta_{\text{cum}}$, $\Delta_s$), and $\tanh$-gated cosine alignment $\mathcal{L}_{\cos}$ \\
\bottomrule
\end{tabular}
}
\end{table}

\section{Benchmark Tasks and Data Splits}

\begin{figure}[!htbp]
\centering
\includegraphics[width=0.98\textwidth]{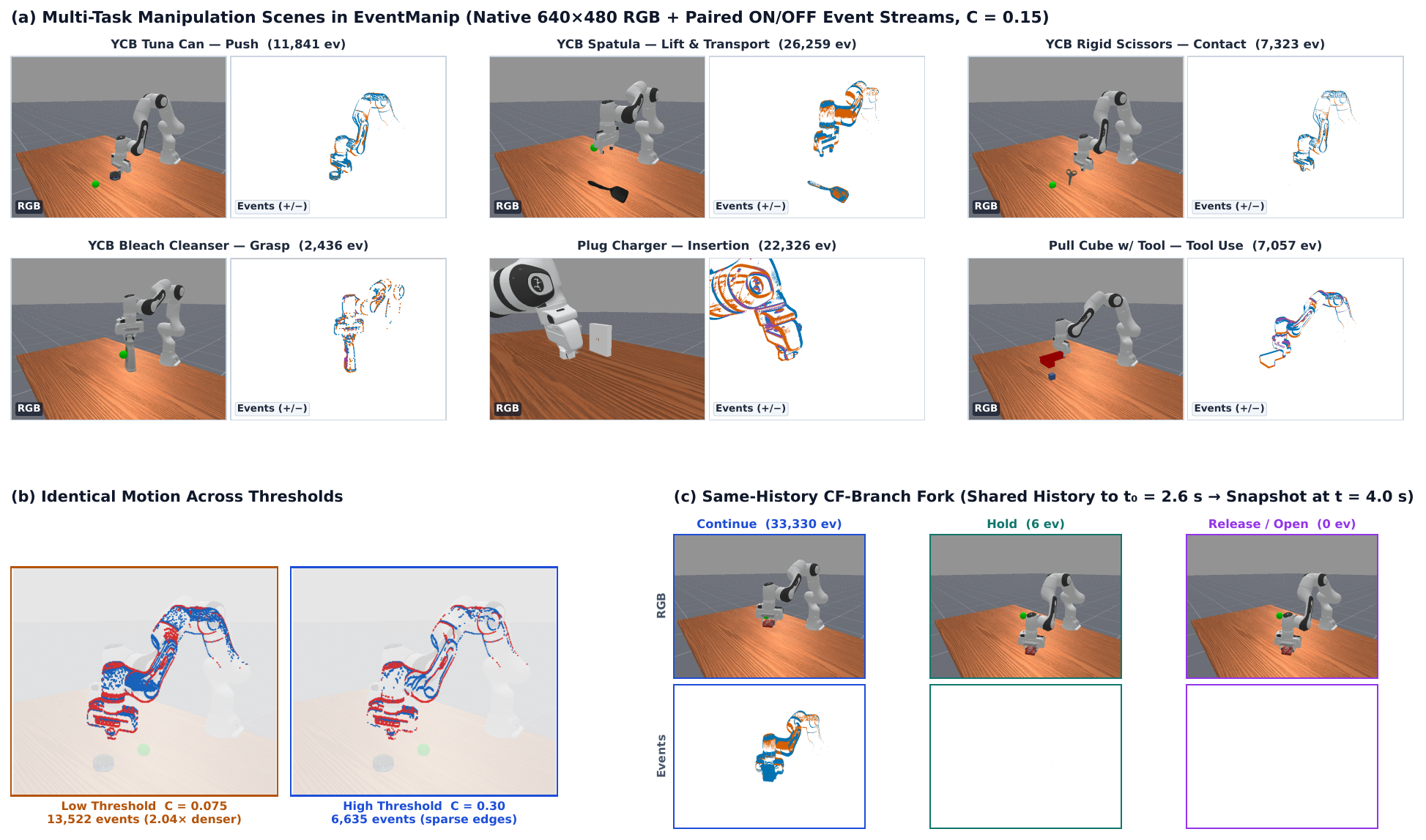}
\caption{\textbf{Visual Gallery of \eventdata{}.} \emph{(a)} Six manipulation tasks showing RGB frames alongside paired ON/OFF polarity event streams ($C=0.15$). \emph{(b)} Identical 3D robot motion recorded at low threshold ($C=0.075$, 13,522 events) vs.\ high threshold ($C=0.30$, 6,635 events). \emph{(c)} Same-history \textsc{CF-Branch} 3-way fork on a YCB gelatin box branching at $t_0=2.6$~s into \emph{Continue} (33,330 events), \emph{Hold} (6 events), and \emph{Release} (0 events) at $t=4.0$~s.}
\label{fig:dataset_gallery}
\end{figure}

Table~\ref{tab:appendix_tasks} lists condition counts across tasks and splits (1,823 conditions spanning 1,757 trajectories and 9,115 streams: 75.6\% train, 7.6\% validation, and 16.7\% held-out test), and Figure~\ref{fig:dataset_gallery} visualizes representative RGB scenes, paired ON/OFF event streams, five-threshold density shifts, and a 3-way \textsc{CF-Branch} fork. Every 100~Hz task uses an 80/10/10 object-stratified, trajectory-disjoint split (\textsc{100Hz-Val/Test}, $n=123$ each). Table~\ref{tab:exp_isolation} summarizes the training and evaluation splits for the combined 100/1600~Hz setup and the two standalone 1600~Hz setups.

\textbf{Public Release.}
The complete \eventdata{} benchmark across all experimental splits (\textsc{Unified-Dual}, \textsc{100Hz-Val}, \textsc{100Hz-Test}, \textsc{1600Hz-AllObj}, \textsc{1600Hz-HeldGrp}, and \textsc{CF-Branch}), standardized evaluation protocol, and reference implementations will be made publicly available upon publication.

\begin{table}[!htbp]
\centering
\caption{\textbf{\eventdata{} Task and Partition Inventory (1,379 Train [75.6\%] / 139 Val [7.6\%] / 305 Test [16.7\%]).}}
\label{tab:appendix_tasks}
\renewcommand{\arraystretch}{0.90}
{\footnotesize
\begin{tabular}{@{}lcccc@{}}
\toprule
Manipulation Task & Cadence & Train & Val & Held-Out Test \\
\midrule
YCB Tabletop (24 Objects)$^\dagger$ & 1600 Hz & 396 & 16 & 83 \\
YCB Tabletop & 100 Hz & 214 & 26 & 26 \\
Pull Cube w/ Tool & 100 Hz & 160 & 20 & 20 \\
Side Peg Insertion & 100 Hz & 160 & 20 & 20 \\
Plug Charger & 100 Hz & 160 & 20 & 20 \\
Stack Cube & 100 Hz & 105 & 13 & 13 \\
Place Sphere & 100 Hz & 80 & 8 & 8 \\
Lift Peg Upright & 100 Hz & 24 & 4 & 4 \\
Pick Cube & 100 Hz & 24 & 4 & 4 \\
Push Cube & 100 Hz & 24 & 4 & 4 \\
Stack Pyramid & 100 Hz & 24 & 4 & 4 \\
Roll Ball & 100 Hz & 8 & 0 & 0 \\
Multi-Action \textsc{CF-Branch} & 100 Hz & 0 & 0 & 99 (33$\times$3) \\
\midrule
\textbf{Benchmark Total} & \textbf{Dual} & \textbf{1,379 (75.6\%)} & \textbf{139 (7.6\%)} & \textbf{305 (16.7\%)} \\
\bottomrule
\end{tabular}
}
\vspace{4pt}\parbox{0.92\textwidth}{\raggedright\footnotesize $^\dagger$Partition of the 495-trajectory 1600~Hz YCB corpus (\textsc{1600Hz-AllObj}: 396 train / 99 held-out = 16 \textsc{1600Hz-Val} + 83 test). The joint \textsc{Unified-Dual} setup trains on $983$ 100~Hz + $479$ 1600~Hz trajectories ($1,462$ train / $139$ val) and is evaluated on \textsc{100Hz-Val}, \textsc{100Hz-Test}, \textsc{1600Hz-Val} ($16$), and \textsc{CF-Branch} (Table~\ref{tab:exp_isolation}).}
\end{table}

\begin{table}[!htbp]
\centering
\caption{\textbf{Training and Evaluation Splits Across Experimental Setups.}}
\label{tab:exp_isolation}
\footnotesize
\renewcommand{\arraystretch}{1.05}
\setlength{\tabcolsep}{4pt}
\begin{tabular}{@{}>{\raggedright\arraybackslash}p{0.15\textwidth}>{\raggedright\arraybackslash}p{0.12\textwidth}>{\raggedright\arraybackslash}p{0.20\textwidth}>{\raggedright\arraybackslash}p{0.24\textwidth}>{\raggedright\arraybackslash}p{0.22\textwidth}@{}}
\toprule
Setup & Init & Training Set ($C_{\text{train}}$) & Evaluation Sets & Split Rule \\
\midrule
\textbf{\textsc{Unified-Dual}} & Random & $1,462$ ($983$ 100Hz + $479$ 1600Hz) & \textsc{100Hz-Val} (123), \textsc{100Hz-Test} (123), \textsc{1600Hz-Val} (16), \textsc{CF-Branch} (99) & Disjoint trajectories and action forks \\
\textbf{\textsc{1600Hz-AllObj}} & Random & $396$ 1600Hz (24 YCB objects, 80\%) & \textsc{1600Hz-AllObj} ($99 = 16$ val + $83$ test, 20\%) & 1600~Hz only; 80/20 object-group split \\
\textbf{\textsc{1600Hz-HeldGrp}} & Random & $371$ 1600Hz (24 YCB objects) & \textsc{1600Hz-HeldGrp} ($16$: 8 unseen scene-object groups) & 1600~Hz only; held-out object setups \\
\bottomrule
\end{tabular}
\end{table}

\section{Per-Task Results, Extra Variants, and Confidence Intervals}

This appendix gathers the detailed diagnostic tables supporting Section~4: moving-vs.-stationary and 1600~Hz threshold/horizon splits (Table~\ref{tab:thresh_horizon}), base-objective component ablations (Table~\ref{tab:ablation_design}), per-task \textsc{100Hz-Test} performance and paired cluster-bootstrap 95\% confidence intervals (Tables~\ref{tab:blind_test94_pertask}--\ref{tab:paired_cis}), and additional \dewmacc{}/\dewminv{} variants alongside per-task \textsc{100Hz-Val} results (Tables~\ref{tab:app_variants}--\ref{tab:pertask_10}).

\begin{table}[!htbp]
\centering
\caption{\textbf{Moving vs.\ Stationary Regimes (\textsc{100Hz-Val} \& \textsc{100Hz-Test}), 1600~Hz Threshold/Horizon Span (\textsc{1600Hz-HeldGrp}), and Ablations (cm).}}
\label{tab:thresh_horizon}
\renewcommand{\arraystretch}{1.05}
\resizebox{\textwidth}{!}{%
\setlength{\tabcolsep}{4.5pt}
\begin{tabular}{@{}l|cc|cc|cc@{}}
\toprule
& \multicolumn{2}{c|}{\textsc{100Hz-Val} (cm)} & \multicolumn{2}{c|}{\textsc{100Hz-Test} (cm, Drift)} & \multicolumn{2}{c}{\textsc{1600Hz-HeldGrp} (cm)} \\
Method & Mov 0.1/0.2/0.4s & Stat 0.4s & Mov 0.1/0.2/0.4s (Dr.) & Stat 0.4s (Dr.) & $C{=}0.075\,/\,0.15\,/\,0.30$ & 0.1 / 0.2 / 0.4s \\
\midrule
\textsc{DreamerV3-DR}~\blcite{hafner2025mastering}{Nature 2025} & 4.73 / 5.18 / 6.89 & 8.65 & 4.36 / 4.69 / 6.04 (0.88) & 7.68 (0.90) & 7.18 / 7.27 / 7.25 & 7.06 / 7.18 / 7.46 \\
\textsc{SPR}~\blcite{schwarzer2021data}{ICLR 2021} & 4.53 / 5.38 / 7.20 & 8.72 & 4.50 / 5.05 / 6.48 (1.12) & 7.82 (1.04) & 7.14 / 7.17 / 7.21 & 6.98 / 7.16 / 7.39 \\
\textsc{EST+Voxel}~\blcitetwo{gehrig2019end}{ICCV 2019}{zhu2019unsupervised}{CVPR 2019} & 4.16 / 5.23 / 6.79 & 8.62 & 4.36 / 4.89 / 6.02 (0.91) & 7.78 (0.94) & 6.85 / 6.89 / 7.00 & 6.72 / 6.80 / 7.21 \\
\textsc{Event-SSM}~\blcite{zubic2024state}{CVPR 2024} & 4.77 / 6.29 / 7.07 & 8.62 & 4.52 / 5.26 / 6.28 (1.19) & 7.79 (0.99) & 7.00 / 7.05 / 7.19 & 6.92 / 7.05 / 7.26 \\
\textsc{SAST}~\blcite{peng2024sast}{CVPR 2024} & 4.97 / 5.77 / 7.47 & 8.44 & 3.91 / 4.57 / 5.52 (0.57) & 7.57 (0.68) & 6.91 / 6.99 / 7.06 & 6.64 / 7.13 / 7.17 \\
\textsc{Denoised-MDP}~\blcite{wang2022denoised}{ICML 2022} & 4.41 / 5.11 / 6.97 & 8.82 & 4.12 / 4.57 / 5.54 (0.94) & 7.94 (0.92) & 7.11 / 7.18 / 7.20 & 6.97 / 7.13 / 7.41 \\
\midrule
\textbf{\dewm{}} & 4.17 / \textbf{4.24} / \textbf{4.61} & \textbf{7.50} & \textbf{3.80 / 3.90 / 3.83 (0.28)} & \textbf{6.64 (0.24)} & \textbf{6.35 / 6.40 / 6.46} & \textbf{6.28 / 6.38 / 6.55} \\
\midrule
\emph{w/o} Disentangle & 4.14 / 4.48 / 5.08 & 7.59 & 4.01 / 3.90 / 4.15 (0.95) & 6.70 (0.83) & 6.59 / 6.63 / 6.74 & 6.74 / 6.56 / 6.64 \\
\emph{w/o} Mag.--Dir. & \textbf{4.01} / 4.67 / 5.73 & 7.72 & 4.00 / 4.17 / 4.95 (0.39) & 6.96 (0.39) & 6.51 / 6.57 / 6.65 & 6.52 / 6.58 / 6.61 \\
\bottomrule
\end{tabular}%
}
\end{table}

\begin{table}[!htbp]
\centering
\caption{\textbf{Base-Objective Component Ablations (100/1600~Hz + \textsc{CF-Branch}).}}
\label{tab:ablation_design}
\renewcommand{\arraystretch}{1.05}
{\footnotesize
\setlength{\tabcolsep}{4pt}
\begin{tabular}{@{}lcccc@{}}
\toprule
Ablation Variant & \textsc{100Hz-Val} Pos & Unseen-$C$ Drift & Branch / Regret & CR Rank \\
\midrule
\textbf{\dewm{} (Base Ref.)} & 6.99 & 0.37 & 8.85 / 0.82 & 100.0\% \\
Uniform Horizon Weighting & \textbf{6.73} & 0.42 & 8.17 / \textbf{0.11} & 100.0\% \\
Multiplicative Rate Decoder & 6.87 & \textbf{0.32} & 7.75 / 1.73 & 100.0\% \\
Swapped Count Decoder Only & 6.97 & 0.36 & 9.07 / 1.74 & 100.0\% \\
Pointwise $L_2$ Rollout (\emph{w/o} Directional Loss) & 6.98 & 0.36 & 8.85 / 1.30 & 100.0\% \\
Undecayed Multi-Step KL & 6.90 & 0.38 & 7.36 / 2.31 & 96.0\% \\
\midrule
\emph{w/o} Disentangle & 7.12 & 0.91 & \textbf{6.92} / 3.23 & 83.2\% \\
\emph{w/o} Mag.--Dir. & 7.09 & 0.37 & 7.72 / 0.98 & 100.0\% \\
\bottomrule
\end{tabular}
}
\end{table}

\begin{table}[!htbp]
\centering
\caption{\textbf{Per-Task Held-Out \textsc{100Hz-Test} Generalization (Pos RMSE cm / Unseen-$C$ Drift cm).}}
\label{tab:blind_test94_pertask}
\renewcommand{\arraystretch}{1.05}
\resizebox{\textwidth}{!}{%
\begin{tabular}{@{}l|cccccc|c@{}}
\toprule
Task (\textsc{100Hz-Test}) & \textsc{DreamerV3-DR}~\blcite{hafner2025mastering}{Nature 2025} & \textsc{SPR}~\blcite{schwarzer2021data}{ICLR 2021} & \textsc{EST+Voxel}~\blcite{gehrig2019end}{ICCV 2019} & \textsc{Event-SSM}~\blcite{zubic2024state}{CVPR 2024} & \textsc{SAST}~\blcite{peng2024sast}{CVPR 2024} & \textsc{Denoised-MDP}~\blcite{wang2022denoised}{ICML 2022} & \textbf{\dewm{}} \\
\midrule
Lift Peg Upright & 6.11 (1.19) & 6.10 (1.27) & 6.05 (1.04) & 6.91 (0.75) & 6.38 (0.72) & 6.53 (1.08) & \textbf{3.22 (0.42)} \\
YCB Tabletop & 9.26 (1.04) & 9.14 (1.13) & 8.95 (0.97) & 8.94 (0.94) & 8.92 (0.67) & 9.31 (1.02) & \textbf{8.53 (0.33)} \\
Side Peg Insertion & 6.10 (0.83) & 5.99 (0.95) & 6.11 (0.80) & 5.98 (0.87) & 6.20 (0.77) & 6.30 (0.90) & \textbf{5.45 (0.27)} \\
Pick Cube & 4.15 (0.74) & 4.54 (0.88) & 4.37 (0.67) & 4.22 (0.80) & 4.18 (0.36) & 4.12 (0.75) & \textbf{3.28 (0.27)} \\
Place Sphere & 3.27 (0.82) & 3.40 (0.71) & 3.53 (0.67) & 3.59 (0.88) & 3.21 (0.67) & 3.37 (0.76) & \textbf{2.69 (0.28)} \\
Plug Charger & 4.92 (0.71) & 5.17 (0.74) & 4.99 (0.73) & 4.74 (0.80) & 4.82 (0.75) & 4.61 (0.74) & \textbf{4.17 (0.23)} \\
Pull Cube w/ Tool & 7.30 (0.92) & 7.64 (1.05) & 7.61 (0.83) & 7.74 (1.05) & 7.41 (0.63) & 7.14 (0.93) & \textbf{6.43 (0.32)} \\
Push Cube & 4.64 (0.50) & 4.45 (0.59) & 4.52 (0.48) & \textbf{4.18} (0.46) & 4.20 (0.28) & 4.45 (0.57) & 4.44 (\textbf{0.18}) \\
Stack Cube & 5.32 (0.87) & 5.51 (0.93) & 5.70 (0.85) & 6.29 (0.87) & 5.43 (0.50) & 5.44 (0.89) & \textbf{4.95 (0.27)} \\
Stack Pyramid & 10.46 (1.36) & 11.58 (1.87) & 11.68 (1.31) & 11.81 (1.40) & 10.45 (0.89) & 11.86 (1.58) & \textbf{10.20 (0.36)} \\
\bottomrule
\end{tabular}%
}
\end{table}

\begin{table}[!htbp]
\centering
\caption{\textbf{Paired Cluster-Bootstrap 95\% Confidence Intervals Across Benchmarks (cm; Negative Favors \dewm{}).}}
\label{tab:paired_cis}
\renewcommand{\arraystretch}{1.05}
\resizebox{\textwidth}{!}{%
\begin{tabular}{@{}l|cc|cc|cc|cc|c@{}}
\toprule
\dewm{} vs.\ Comparator & \textsc{100Hz-Val} Pos & \textsc{100Hz-Val} Drift & \textsc{100Hz-Test} Pos & \textsc{100Hz-Test} Drift & \textsc{HeldGrp} Pos & \textsc{HeldGrp} Drift & \textsc{AllObj} Pos & \textsc{AllObj} Drift & \textsc{CF-Branch} Shift \\
\midrule
vs.\ \textsc{DreamerV3-DR}~\blcite{hafner2025mastering}{Nature 2025} & [-1.15, -0.68] & [-0.77, -0.53] & [-1.05, -0.62] & [-0.75, -0.52] & [-1.37, -0.20] & [-0.87, -0.38] & [-1.05, -0.41] & [-0.74, -0.46] & [-5.80, -0.83] \\
vs.\ \textsc{SPR}~\blcite{schwarzer2021data}{ICLR 2021} & [-1.26, -0.79] & [-0.85, -0.59] & [-1.17, -0.77] & [-0.85, -0.58] & [-1.13, -0.35] & [-0.70, -0.39] & [-0.87, -0.25] & [-0.56, -0.41] & [-5.09, -1.81] \\
vs.\ \textsc{EST+Voxel}~\blcitetwo{gehrig2019end}{ICCV 2019}{zhu2019unsupervised}{CVPR 2019} & [-1.21, -0.72] & [-0.71, -0.48] & [-1.17, -0.61] & [-0.65, -0.44] & [-1.08, -0.04] & [-0.67, -0.33] & [-0.82, -0.38] & [-0.61, -0.43] & [-3.35, -1.62] \\
vs.\ \textsc{Denoised-MDP}~\blcite{wang2022denoised}{ICML 2022} & [-1.22, -0.65] & [-0.79, -0.52] & [-1.14, -0.60] & [-0.76, -0.51] & [-1.45, -0.31] & [-0.75, -0.38] & [-1.20, -0.62] & [-0.81, -0.53] & [-6.42, -1.36] \\
\midrule
vs.\ \emph{w/o} Disentangle & [-0.53, -0.03] & [-0.87, -0.51] & [-0.43, -0.02] & [-0.84, -0.51] & [-0.69, 0.44] & [-0.58, -0.25] & [-0.70, 0.03] & [-0.39, -0.26] & [-1.22, -0.45] \\
vs.\ \emph{w/o} Mag.--Dir. & [-0.53, -0.09] & [-0.13, -0.04] & [-0.43, -0.14] & [-0.13, -0.04] & [-0.62, 0.32] & [-0.20, -0.06] & [-1.02, 0.03] & [-0.16, -0.08] & [-1.26, -0.58] \\
\bottomrule
\end{tabular}%
}
\end{table}

\begin{table}[!htbp]
\centering
\caption{\textbf{Comparison of Unified \dewm{} with Additional Variants Across Benchmarks.}}
\label{tab:app_variants}
\renewcommand{\arraystretch}{1.05}
\resizebox{\textwidth}{!}{%
\begin{tabular}{@{}l|ccc|c|cc|c@{}}
\toprule
Variant & \textsc{100Hz-Val} (Pos / Vel / Drift) & \textsc{100Hz-Test} (Pos / Vel / Drift) & \textsc{1600Hz-Val} (Pos / Drift) & \textsc{HeldGrp} Pos (Drift) & \textsc{AllObj} Pos (Drift) & \textsc{CF-Branch} (RMSE / Height Rank / Shift) \\
\midrule
\textbf{\dewmacc{}} & \textbf{6.75} / 5.53 / 0.41 & 6.14 / \textbf{5.61} / 0.41 & 6.43 / 0.38 & \textbf{6.10} (0.43) & \textbf{8.18} (0.46) & \textbf{7.91} / 93.3\% / 0.37 \\
\textbf{\dewminv{}} & 6.93 / \textbf{5.47} / 0.38 & 6.23 / 5.69 / 0.37 & \textbf{6.41} / 0.34 & 6.37 (0.38) & 8.44 (0.41) & 9.02 / 98.3\% / 0.27 \\
\textbf{\dewm{}} & 6.84 / 5.59 / \textbf{0.29} & \textbf{6.13} / 5.74 / \textbf{0.29} & 6.50 / \textbf{0.29} & 6.40 (\textbf{0.34}) & 8.19 (\textbf{0.38}) & 8.15 / \textbf{100.0\%} / \textbf{0.22} \\
\bottomrule
\end{tabular}%
}
\end{table}

\begin{table}[!htbp]
\centering
\caption{\textbf{Per-Task \textsc{100Hz-Val} ($n=123$) Results Across 10 Tasks (3 Seeds, Pos RMSE / Unseen-$C$ Drift cm).}}
\label{tab:pertask_10}
\renewcommand{\arraystretch}{1.05}
\resizebox{\textwidth}{!}{%
\begin{tabular}{@{}lc|cccc|ccc@{}}
\toprule
Task (\textsc{100Hz-Val}, 3 Seeds) & $n$ & \textsc{DreamerV3-DR}~\blcite{hafner2025mastering}{Nature 2025} & \textsc{SPR}~\blcite{schwarzer2021data}{ICLR 2021} & \textsc{EST+Voxel}~\blcite{gehrig2019end}{ICCV 2019} & \textsc{Denoised-MDP}~\blcite{wang2022denoised}{ICML 2022} & \textbf{\dewmacc{}} & \textbf{\dewminv{}} & \textbf{\dewm{}} \\
\midrule
Lift Peg Upright & 4 & 7.89 (1.26) & 8.30 (1.55) & 7.48 (1.03) & 8.11 (1.25) & 5.82 (0.55) & 5.74 (\textbf{0.50}) & \textbf{5.72 (0.50)} \\
YCB Tabletop & 26 & 9.88 (1.02) & 9.81 (1.05) & 9.81 (0.98) & 10.05 (0.99) & \textbf{9.15} (0.41) & 9.49 (0.36) & 9.50 (\textbf{0.30}) \\
Side Peg Insertion & 20 & 6.00 (0.87) & 6.12 (0.95) & 5.99 (0.80) & 6.33 (0.99) & \textbf{5.31} (0.40) & 5.55 (0.36) & 5.37 (\textbf{0.29}) \\
Pick Cube & 4 & 3.67 (0.72) & 3.76 (0.80) & 4.32 (0.79) & 3.47 (0.74) & 3.17 (0.41) & 3.17 (0.36) & \textbf{3.07 (0.28)} \\
Place Sphere & 8 & 3.24 (0.85) & 3.38 (0.79) & 3.46 (0.63) & 3.34 (0.79) & \textbf{2.62} (0.38) & 2.76 (0.35) & 2.70 (\textbf{0.27}) \\
Plug Charger & 20 & 5.84 (0.78) & 6.36 (0.78) & 5.90 (0.86) & 5.67 (0.78) & 5.35 (0.33) & 5.37 (0.34) & \textbf{5.22 (0.24)} \\
Pull Cube w/ Tool & 20 & 9.67 (0.99) & 9.56 (1.11) & 9.34 (0.93) & 9.20 (0.96) & \textbf{7.99} (0.51) & 8.28 (0.48) & 8.20 (\textbf{0.32}) \\
Push Cube & 4 & 3.89 (0.48) & 3.88 (0.57) & 3.93 (0.43) & 3.63 (0.59) & 3.65 (0.25) & 3.71 (0.22) & \textbf{3.46 (0.16)} \\
Stack Cube & 13 & 6.00 (0.84) & 6.18 (0.94) & 6.51 (0.80) & 6.38 (0.92) & 5.66 (0.38) & \textbf{5.42} (0.32) & 5.49 (\textbf{0.26}) \\
Stack Pyramid & 4 & 10.76 (1.43) & 10.92 (1.59) & 10.64 (1.55) & 10.89 (1.49) & 8.61 (0.60) & 8.87 (0.51) & \textbf{8.32 (0.38)} \\
\bottomrule
\end{tabular}%
}
\end{table}

\section{Proof of Proposition~2, Action-Branch Metrics, and Error Breakdown}

\textbf{Proof of Proposition~2.}
Consider paired views $(A, B)$ of physical state $x_t$ at thresholds $(C_A, C_B)$ with $\mathbf{n}_t^{(B)} \perp\!\!\!\perp C_A \mid (x_t, C_B)$, where $z_t = (d_t, s_t)$ comprises continuous state $d_t$ and categorical state $s_t \sim q_t$. \emph{(i)~Unconditioned count reconstruction:} Under squared-error reconstruction $\mathcal{L}_{\text{rec}}(D_{\text{cnt}}(z_t^{(A)}), \mathbf{n}_t^{(A)})$ without $u_t$, any threshold-invariant $z_t = f(x_t)$ incurs excess risk $\mathbb{E}[\mathrm{Var}(\mathbb{E}[\mathbf{n}_t^{(A)} \mid x_t, C_A] \mid x_t)] > 0$ whenever $\mathbb{E}[\mathbf{n}_t \mid x_t, C]$ varies with $C$ (as counts scale inversely with $C$). \emph{(ii)~Conditionally sufficient $u_t$:} Suppose $u_t$ is conditionally sufficient for its view's threshold $C$ given $x_t$, so $\mathbb{E}[\mathbf{n}_t^{(B)} \mid x_t, u_t^{(B)}, C_A] = \mathbb{E}[\mathbf{n}_t^{(B)} \mid x_t, C_B]$. For any threshold-invariant sufficient state $z_t = f(x_t)$ satisfying $\mathbb{E}[\mathbf{n}_t \mid f(x_t), C] = \mathbb{E}[\mathbf{n}_t \mid x_t, C]$, the Bayes predictor $D_{\text{cnt}}^*(f(x_t), u_t) = \mathbb{E}[\mathbf{n}_t \mid x_t, C]$ minimizes both same-view decoding $D_{\text{cnt}}(z_t^{(A)}, u_t^{(A)})$ and cross-view swapped decoding $D_{\text{cnt}}(z_t^{(A)}, u_t^{(B)})$ for any pairing distribution $p(C_A, C_B)$ (including $C_A \neq C_B$). \emph{(iii)~Approximate $u_t$ under independent vs.\ distinct-pair sampling:} When $u_t$ is approximate ($\mathbb{E}[\mathbf{n}_t^{(A)} \mid x_t, C_A] \neq \mathbb{E}[\mathbf{n}_t^{(A)} \mid x_t, u_t^{(A)}]$), same-view decoding directly rewards encoding view-$A$ gain residuals $\mathbf{n}_t^{(A)} - \mathbb{E}[\mathbf{n}_t^{(A)} \mid x_t, u_t^{(A)}]$ inside $z_t^{(A)}$. Under independent threshold pairing ($C_A \perp\!\!\!\perp C_B$ with conditionally independent sensor noise), $C_A \perp\!\!\!\perp (\mathbf{n}_t^{(B)}, u_t^{(B)}) \mid x_t$, so $\mathbb{E}[\mathbf{n}_t^{(B)} \mid x_t, u_t^{(B)}, C_A] = \mathbb{E}[\mathbf{n}_t^{(B)} \mid x_t, u_t^{(B)}]$ and encoding $C_A$ in $z_t^{(A)}$ yields zero reduction in $\mathcal{L}_{\text{swap}}$. Under finite-set without-replacement pairing ($C_A \neq C_B$ from $C_{\text{train}}$), the exclusion constraint induces negative correlation ($p(C_B \mid C_A) \neq p(C_B)$: e.g., on three thresholds with uninformative $u_t^{(B)}$, minimal $C_A$ restricts $C_B$ to the upper two levels whereas maximal $C_A$ restricts $C_B$ to the lower two levels, yielding distinct conditional expectations $\mathbb{E}[\mathbf{n}_t^{(B)} \mid x_t, u_t^{(B)}, C_A]$). Swapped decoding removes the direct same-view gain shortcut, while threshold-informative $u_t$ and cross-view alignment $\mathcal{L}_{\text{inv}}$ jointly suppress the remaining exclusion correlation. \emph{(iv)~Joint invariance regularization:} Under a shared encoder, $\mathcal{L}_{\text{pair}}$ and $\mathcal{L}_{\text{dyn-inv}}$ enforce agreement between $d_t^{(A)}$ and $d_t^{(B)}$, $\mathrm{JS}$ and $\mathcal{L}_{\text{info}}$ align $q_t^{(A)}$ and $q_t^{(B)}$, and $D_{\text{geom}}(z_t) \to \hat{\mathbf{g}}_t$ together with $\mathrm{KL}(\bar{q}_t \| \mathcal{U})$ prevent constant-state collapse. $\square$

\textbf{Counterfactual 3-Way Action Regret and Pairwise Ranking.}
For outcome $R \in \{R_z, R_g\}$ (terminal height or negative goal distance at $t_0+0.8$~s) over candidate branches $\mathcal{B}=\{\text{cont},\text{hold},\text{rel}\}$ and $|\mathcal{C}|=5$ thresholds, \textbf{Decision Regret} measures 3-way argmax suboptimality over $\mathcal{B}$:
\[
\mathrm{Regret}_{3\text{-way}} = \frac{1}{|\mathcal{C}||D|}\sum_{C\in\mathcal{C}}\sum_{i\in D}\Big[\max_{b\in\mathcal{B}} R^{\text{true}}(i,b) - R^{\text{true}}\!\big(i,\arg\max_{b\in\mathcal{B}}\hat{R}_C(i,b)\big)\Big],
\]
evaluated on diverging triples $D=\{i : \max_{b\in\mathcal{B}} R^{\text{true}}(i,b) - \min_{b\in\mathcal{B}} R^{\text{true}}(i,b) \ge 2\text{ cm}\}$ ($|D_z|=20/33$ height, $|D_g|=26/33$ goal at 0.8~s; $|D_z|=21/33$, $|D_g|=26/33$ at 1.2~s). \textbf{Cont./Rel.\ Ranking Accuracy} evaluates binary pairwise ordering between active continuation and release:
\[
\mathrm{Rank}_{\text{CR}} = \frac{1}{|\mathcal{C}||M|}\sum_{C\in\mathcal{C}}\sum_{i\in M}\mathbb{I}\!\Big[\big(\hat{R}_C(i,\text{cont})>\hat{R}_C(i,\text{rel})\big) = \big(R^{\text{true}}(i,\text{cont})>R^{\text{true}}(i,\text{rel})\big)\Big],
\]
on diverging pairs $M=\{i : |R^{\text{true}}(i,\text{cont})-R^{\text{true}}(i,\text{rel})| \ge 2\text{ cm}\}$ ($|M_z|=20/33$, $|M_g|=25/33$ at 0.8~s). Across all five thresholds and three random seeds, \dewm{} achieves 100.0\% pairwise ranking accuracy together with low 3-way decision regrets (0.21~cm height and 0.13~cm goal at 0.8~s; Table~\ref{tab:forks_3seed}).

\textbf{Observation-History Conditioning.}
Permuting pre-$t_0$ event histories across scenes while holding post-$t_0$ candidate actions fixed evaluates visual-history conditioning across 33 action triples, five thresholds, and three seeds. Under mismatched visual histories, \dewm{}'s branch RMSE increases from \textbf{8.15 $\pm$ 0.40} to \textbf{9.75 $\pm$ 0.50~cm}, 0.8/1.2~s goal regret increases from \textbf{0.13 / 1.08} to \textbf{0.55 / 1.46~cm}, and \emph{cont.}--\emph{rel.} branch-difference RMSE increases from \textbf{9.95 $\pm$ 0.58} to \textbf{10.23 $\pm$ 0.16~cm} (while \textsc{DreamerV3-DR} shifts from $12.09 \pm 4.76$ to $13.67 \pm 5.12$~cm), showing that predictions condition directly on the encoded pre-fork visual state.

\begin{figure}[!htbp]
\centering
\includegraphics[width=0.98\textwidth]{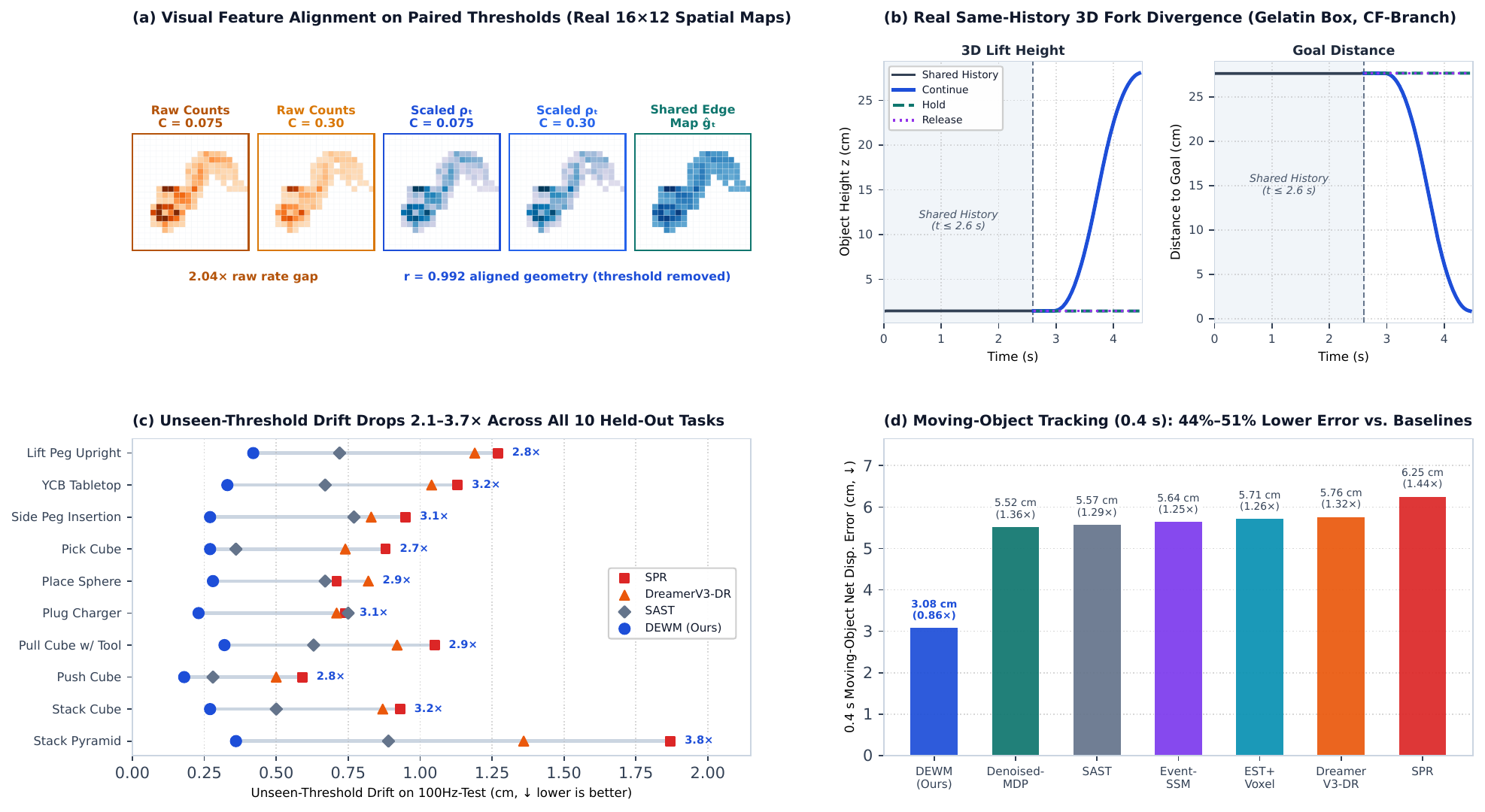}
\caption{\textbf{Qualitative Feature Separation, 3D Fork Trajectories, and Per-Task Generalization.} \emph{(a)} Spatial event maps on paired thresholds ($C=0.075$ vs.\ $0.30$): raw counts differ by $2.04\times$, while active-pixel scaled rates $\rho_t$ align at $r=0.992$ and feed shared edge map $\hat{\mathbf{g}}_t$. \emph{(b)} Real 3D lift height and goal-distance trajectories from the gelatin-box \textsc{CF-Branch} fork ($t_0=2.6$~s). \emph{(c)} Unseen-threshold drift drops across all 10 held-out \textsc{100Hz-Test} tasks. \emph{(d)} 0.4~s moving-object displacement error showing \dewm{} ($0.86\times$) avoiding baseline $1.25$--$1.44\times$ overshoot.}
\label{fig:qualitative_results}
\end{figure}

\textbf{Error Decomposition and Motion Amplitude.}
Figure~\ref{fig:qualitative_results} visualizes paired-threshold feature alignment, real 3D \textsc{CF-Branch} trajectories, per-task drift reductions across all 10 held-out tasks, and 0.4~s moving-object tracking. To separate initial state estimation from forward dynamics, Table~\ref{tab:app_err_decomp} decomposes \textsc{100Hz-Test} prediction error across horizons $\tau \in \{0.1, 0.2, 0.4\}$~s into initial $t_0$-localization error $\|\hat{x}_{t_0}-x_{t_0}\|$ (6.18--6.41~cm across non-collapsed models; 6.30~cm for \dewm{}) and net predicted displacement error $\|(\hat{x}_{t_0+\tau}-\hat{x}_{t_0}) - (x_{t_0+\tau}-x_{t_0})\|$. Prior to contact, stationary objects emit no events over the observation window, yielding a 6.70--6.87~cm static initial localization baseline across all models (versus 3.58--4.08~cm during motion). In net displacement across all horizons, \dewm{} achieves the lowest overall error among all learned models (\textbf{2.34~cm} overall and \textbf{2.31~cm} while stationary, compared with 4.14--4.56~cm for external baselines). During active object motion across 0.1--0.4~s, \dewm{} reduces net displacement error to \textbf{2.48~cm}, a 44\%--49\% reduction below external learned baselines (4.43--4.91~cm). At the 0.4~s horizon (Table~\ref{tab:app_motion_amp}, mean active displacement 4.19~cm), \dewm{} attains \textbf{3.08~cm} active-motion error (44\%--51\% below external baselines at 5.52--6.25~cm), calibrated displacement magnitude (\textbf{3.61~cm}, $0.86\times$), the highest directional correlation (\textbf{$r=0.780$}), and the lowest resting amplitude (\textbf{2.56~cm}, compared with 4.33--4.87~cm and $1.25$--$1.44\times$ overshoot among baselines). Pooling the four small tasks ($n=16$) confirms $p<0.05$ across all seeds and external baselines.

\begin{table}[!htbp]
\centering
\caption{\textbf{All-Horizon (0.1--0.4~s) Error Decomposition and Pooled Small-Task ($n=16$) Results (\textsc{100Hz-Test}, 3 Seeds, cm).}}
\label{tab:app_err_decomp}
\renewcommand{\arraystretch}{1.05}
\resizebox{\textwidth}{!}{%
\begin{tabular}{@{}l|cc|ccc|cc@{}}
\toprule
Model (3 Seeds) & $t_0$-Loc & ($xy$ / $z$) & Total & Net Disp. (All / Static) & Net Mov. & Pooled ($n=16$) Tot & Pooled ($n=16$) Net \\
\midrule
\textsc{DreamerV3-DR}~\blcite{hafner2025mastering}{Nature 2025} & 6.28 & (5.91 / 2.12) & 6.85 & 4.18 / 4.08 & 4.53 & 6.90 & 5.18 \\
\textsc{SPR}~\blcite{schwarzer2021data}{ICLR 2021} & 6.29 & (5.89 / 2.19) & 6.98 & 4.37 / 4.24 & 4.91 & 7.40 & 5.46 \\
\textsc{EST+Voxel}~\blcitetwo{gehrig2019end}{ICCV 2019}{zhu2019unsupervised}{CVPR 2019} & 6.32 & (5.95 / 2.14) & 6.93 & 4.14 / 4.02 & 4.55 & 7.36 & 4.92 \\
\textsc{Event-SSM}~\blcite{zubic2024state}{CVPR 2024} & 6.37 & (5.97 / 2.20) & 6.98 & 4.30 / 4.38 & 4.44 & 7.55 & 5.46 \\
\textsc{SAST}~\blcite{peng2024sast}{CVPR 2024} & 6.57 & (6.18 / 2.23) & 6.77 & 4.31 / 4.28 & 4.68 & 6.89 & 5.16 \\
\textsc{Denoised-MDP}~\blcite{wang2022denoised}{ICML 2022} & 6.41 & (6.02 / 2.18) & 6.94 & 4.56 / 4.55 & 4.43 & 7.56 & 5.59 \\
\textsc{JEPA+VICReg}~\blcitetwo{assran2023self}{CVPR 2023}{bardes2022vicreg}{ICLR 2022} & 9.24 & (8.73 / 3.03) & 9.56 & 3.98 / 3.68 & 5.09 & 8.49 & 3.71 \\
\midrule
\emph{w/o} Disentangle & 6.39 & (6.01 / 2.17) & 6.24 & 3.01 / 3.01 & 2.92 & 6.25 & 3.63 \\
\emph{w/o} Mag.--Dir. & \textbf{6.18} & (\textbf{5.80} / 2.13) & 6.38 & 3.12 / 3.08 & 3.25 & 6.78 & 3.70 \\
\textbf{\dewmacc{}} & 6.25 & (5.87 / \textbf{2.13}) & 6.14 & 2.46 / 2.40 & 2.70 & 6.29 & 3.09 \\
\textbf{\dewminv{}} & 6.36 & (5.94 / 2.29) & 6.23 & 2.48 / 2.46 & 2.66 & 6.08 & 3.02 \\
\textbf{\dewm{}} & 6.30 & (5.89 / 2.24) & \textbf{6.13} & \textbf{2.34} / \textbf{2.31} & \textbf{2.48} & \textbf{6.02} & \textbf{2.80} \\
\bottomrule
\end{tabular}%
}
\end{table}

\begin{table}[!htbp]
\centering
\caption{\textbf{Single-Horizon (0.4~s) Starting Error and Motion Amplitude (\textsc{100Hz-Test}, 12 Models; Mean Active Travel 4.19~cm).}}
\label{tab:app_motion_amp}
\renewcommand{\arraystretch}{1.05}
\resizebox{0.92\textwidth}{!}{%
\begin{tabular}{@{}l|cc|ccc@{}}
\toprule
Model & $t_0$-Loc Mov / Stat & Net Mov / Stat & Pred Amp (vs.\ 4.19~cm) & Vec Corr $r \uparrow$ & Rest Amp $\downarrow$ \\
\midrule
\textsc{DreamerV3-DR}~\blcite{hafner2025mastering}{Nature 2025} & 3.68 / 6.79 & 5.76 / 5.43 & 5.52 (1.32$\times$) & 0.511 & 4.33 \\
\textsc{DreamerV3-DR + Norm/Dens.} & 3.65 / 6.78 & 5.04 / 4.82 & 4.67 (1.12$\times$) & 0.524 & 3.88 \\
\textsc{SPR}~\blcite{schwarzer2021data}{ICLR 2021} & 3.85 / 6.77 & 6.25 / 5.74 & 6.04 (1.44$\times$) & 0.497 & 4.64 \\
\textsc{EST+Voxel}~\blcite{gehrig2019end}{ICCV 2019} & 4.08 / 6.79 & 5.71 / 5.55 & 5.28 (1.26$\times$) & 0.469 & 4.36 \\
\textsc{Event-SSM}~\blcite{zubic2024state}{CVPR 2024} & 4.04 / 6.82 & 5.64 / 5.89 & 5.26 (1.25$\times$) & 0.527 & 4.52 \\
\textsc{SAST}~\blcite{peng2024sast}{CVPR 2024} & 4.00 / 7.11 & 5.57 / 5.73 & 5.42 (1.29$\times$) & 0.516 & 4.43 \\
\textsc{Denoised-MDP}~\blcite{wang2022denoised}{ICML 2022} & 4.05 / 6.86 & 5.52 / 6.11 & 5.71 (1.36$\times$) & 0.537 & 4.87 \\
\textsc{JEPA+VICReg}~\blcite{assran2023self}{CVPR 2023} & 8.66 / 9.35 & 6.13 / 4.69 & 5.09 (1.22$\times$) & 0.365 & 3.85 \\
\midrule
\emph{w/o} Disentangle & 3.98 / 6.87 & 3.64 / 3.93 & 4.46 (1.06$\times$) & 0.717 & 3.20 \\
\emph{w/o} Mag.--Dir. & \textbf{3.58} / \textbf{6.70} & 4.21 / 4.23 & 4.30 (1.03$\times$) & 0.638 & 3.41 \\
\textsc{DEWM} (\emph{w/o} Aux-$C$) & 3.67 / 6.85 & 3.44 / 3.36 & 3.74 (0.89$\times$) & 0.731 & 2.68 \\
\textbf{\dewm{}} & 3.63 / 6.84 & \textbf{3.08} / \textbf{3.24} & 3.61 (0.86$\times$) & \textbf{0.780} & \textbf{2.56} \\
\bottomrule
\end{tabular}%
}
\end{table}

\textbf{Threshold Probing.}
Table~\ref{tab:app_leakage} evaluates linear and nonlinear threshold probes on $z_t$ and $u_t$ over \textsc{100Hz-Test} (20.0\% five-way uniform baseline). On $z_t$, linear regression to $\log C$ attains $R^2 = \mathbf{0.000}$ for \dewm{} (compared with $+0.059$ without disentanglement) while achieving the highest linear 3D object position predictability across all models ($R^2 = \mathbf{0.699}$), confirming linear threshold invariance for physical readouts even as nonlinear five-way classification remains 41.5\%. Conversely, the dedicated sensitivity factor $u_t$ captures threshold variation with $R^2 = +0.279 / +0.356$ (linear / nonlinear).

\begin{table}[!htbp]
\centering
\caption{\textbf{Threshold and Position Probes on Held-Out \textsc{100Hz-Test} Latents ($z_t$ vs.\ $u_t$, 14 Models).}}
\label{tab:app_leakage}
\renewcommand{\arraystretch}{1.05}
\resizebox{\textwidth}{!}{%
\begin{tabular}{@{}l|cccc|ccc@{}}
\toprule
Model & \multicolumn{2}{c|}{$z_t \to \log C$ ($R^2$)} & \multicolumn{2}{c|}{$z_t \to C$ 5-Cls (\%)} & $z_t \to x_{t_0}$ ($R^2$) & $u_t \to \log C$ ($R^2$) & Unseen-$C$ Shift \\
 & Linear & \multicolumn{1}{c|}{MLP} & Linear & MLP & Linear & Linear / MLP & $\|\Delta \hat{z}\|/\|\hat{z}\|$ \\
\midrule
\textsc{DreamerV3-DR}~\blcite{hafner2025mastering}{Nature 2025} & +0.017 & -0.028 & 25.5 & 29.0 & 0.658 & --- & 0.62 \\
\textsc{DreamerV3-DR + Norm/Dens.} & +0.018 & -0.042 & 25.4 & 29.6 & 0.646 & --- & 0.55 \\
\textsc{SPR}~\blcite{schwarzer2021data}{ICLR 2021} & +0.022 & -0.054 & 25.3 & 26.6 & 0.639 & +0.005 / +0.004 & 0.62 \\
\textsc{EST+Voxel}~\blcite{gehrig2019end}{ICCV 2019} & +0.029 & -0.019 & 26.6 & 29.2 & 0.638 & --- & 0.65 \\
\textsc{Event-SSM}~\blcite{zubic2024state}{CVPR 2024} & +0.028 & -0.041 & 26.6 & 29.6 & 0.624 & --- & 0.54 \\
\textsc{SAST}~\blcite{peng2024sast}{CVPR 2024} & +0.018 & -0.079 & 27.8 & 29.9 & 0.661 & --- & 0.62 \\
\textsc{Denoised-MDP}~\blcite{wang2022denoised}{ICML 2022} & +0.026 & -0.030 & 25.7 & 28.8 & 0.660 & +0.013 / +0.031 & 0.62 \\
\textsc{JEPA+VICReg}~\blcite{assran2023self}{CVPR 2023} & +0.012 & +0.035 & 33.3 & 47.9 & 0.606 & --- & 0.85 \\
\midrule
\emph{w/o} Disentangle & +0.059 & +0.073 & 27.4 & 40.6 & 0.685 & +0.273 / +0.353 & \textbf{0.45} \\
\emph{w/o} Mag.--Dir. & \textbf{-0.000} & -0.107 & 29.7 & 43.8 & 0.685 & +0.287 / +0.356 & 0.87 \\
Coupled $D_{\text{cnt}}$ & \textbf{-0.006} & -0.106 & 28.1 & 45.3 & 0.681 & +0.176 / +0.306 & 0.75 \\
\emph{w/o} $D_{\text{cnt}}$ & \textbf{+0.002} & -0.037 & 26.4 & 39.3 & 0.665 & +0.176 / +0.306 & 0.64 \\
\textsc{DEWM} (\emph{w/o} Aux-$C$) & \textbf{-0.003} & -0.060 & 28.1 & 45.5 & 0.680 & +0.223 / +0.350 & 0.78 \\
\textbf{\dewm{}} & \textbf{0.000} & -0.080 & 27.7 & 41.5 & \textbf{0.699} & +0.279 / +0.356 & 0.73 \\
\bottomrule
\end{tabular}%
}
\end{table}

\section{Ablation Controls, Camera Noise, and Real \textsc{EVIMO2} Streams}

\textbf{Matched-Objective Controls.}
Table~\ref{tab:app_parity} compares architectural and objective ablations across four splits. Removing the auxiliary threshold predictor (\textsc{DEWM} (\emph{w/o} Aux-$C$)) yields comparable single-trajectory error and drift to \textsc{DEWM (Base)} (6.84/0.37~cm validation and 6.20/0.37~cm test versus 6.82/0.38 and 6.15/0.38~cm), while goal regret increases from 1.06 to 1.41~cm. Augmenting \textsc{DreamerV3-DR} with active-cell normalization and edge maps still produces 0.78--0.83~cm unseen-threshold drift (versus 0.29~cm for \dewm{}). Under the matched base objective, replacing Coupled $D_{\text{cnt}}$ with \textsc{DEWM (Base)} lowers unseen-threshold drift across all four benchmarks (0.44$\to$0.38~cm validation, 0.43$\to$0.38~cm test, 0.43$\to$0.37~cm at 1600~Hz, and 0.35$\to$0.32~cm on branches) and reduces height regret from 1.45 to 0.77~cm. Full \dewm{} reaches \textbf{0.29~cm} test drift and \textbf{0.21/0.13~cm} regret; the matched full-configuration count-decoder ablation appears in Table~\ref{tab:swap_attrib} (Section~\ref{sec:ablations}).

\begin{table}[!htbp]
\centering
\caption{\textbf{Ablation Controls and Matched-Objective \textsc{DEWM (Base)}.}}
\label{tab:app_parity}
\renewcommand{\arraystretch}{1.05}
\resizebox{\textwidth}{!}{%
\begin{tabular}{@{}l|ccc|ccc|ccc|cccc@{}}
\toprule
Model & \multicolumn{3}{c|}{\textsc{100Hz-Val} ($n=123$)} & \multicolumn{3}{c|}{\textsc{100Hz-Test} ($n=123$)} & \multicolumn{3}{c|}{\textsc{1600Hz-Val} ($n=16$)} & \multicolumn{4}{c}{\textsc{CF-Branch} ($n=33$)} \\
 & Pos & Vel & Drift & Pos & Vel & Drift & Pos & Vel & Drift & Branch RMSE & $z_{800}$ / $g_{800}$ & Cont./Rel.\ (\%) & Shift \\
\midrule
\textsc{DreamerV3-DR}~\blcite{hafner2025mastering}{Nature 2025} & 7.66 & 6.33 & 0.91 & 6.84 & 6.46 & 0.89 & 7.00 & 5.05 & 0.79 & 12.09 & 2.14 / 3.96 & 83.7 / 70.4 & 2.29 \\
\textsc{DreamerV3-DR + Norm/Dens.} & 7.54 & 6.31 & 0.83 & 6.81 & 6.21 & 0.78 & 7.00 & 5.15 & 0.96 & 8.84 & 1.98 / 2.47 & 99.0 / 87.7 & 2.60 \\
\emph{w/o} Disentangle & 6.97 & 5.50 & 0.95 & 6.24 & \textbf{5.56} & 0.93 & 6.49 & 4.71 & 0.84 & 7.40 & 2.00 / 2.27 & 91.7 / 92.0 & 0.81 \\
Coupled $D_{\text{cnt}}^\S$ & \textbf{6.75} & \textbf{5.48} & 0.44 & \textbf{6.11} & 5.59 & 0.43 & 6.50 & \textbf{4.65} & 0.43 & \textbf{7.20} & 1.45 / 1.15 & 96.7 / 95.2 & 0.35 \\
\emph{w/o} $D_{\text{cnt}}^\S$ & 7.14 & 5.83 & \textbf{0.28} & 6.34 & 5.94 & \textbf{0.28} & 6.75 & 4.74 & \textbf{0.24} & 8.75 & 0.97 / 1.08 & 95.3 / 96.5 & \textbf{0.19} \\
\textsc{DEWM (Base)}$^\S$ & 6.82 & \textbf{5.48} & 0.38 & 6.15 & 5.61 & 0.38 & \textbf{6.31} & 4.66 & 0.37 & 8.77 & 0.77 / 1.06 & 98.7 / 97.6 & 0.32 \\
\textsc{DEWM} (\emph{w/o} Aux-$C$)$^\S$ & 6.84 & 5.53 & 0.37 & 6.20 & 5.67 & 0.37 & 6.36 & 4.78 & 0.35 & 8.65 & 0.91 / 1.41 & 96.3 / 90.7 & 0.27 \\
\textbf{\dewm{} (Full)} & 6.84 & 5.59 & 0.29 & 6.13 & 5.74 & 0.29 & 6.50 & 4.70 & 0.29 & 8.15 & \textbf{0.21 / 0.13} & \textbf{100.0 / 100.0} & 0.22 \\
\bottomrule
\end{tabular}%
}
\vspace{4pt}\parbox{\textwidth}{\raggedright\footnotesize $^\S$Trained under the base objective prior to uniform horizon weighting ($\gamma_h=1$) and transition alignment.}
\end{table}

\begin{figure}[!htbp]
\centering
\includegraphics[width=0.95\textwidth]{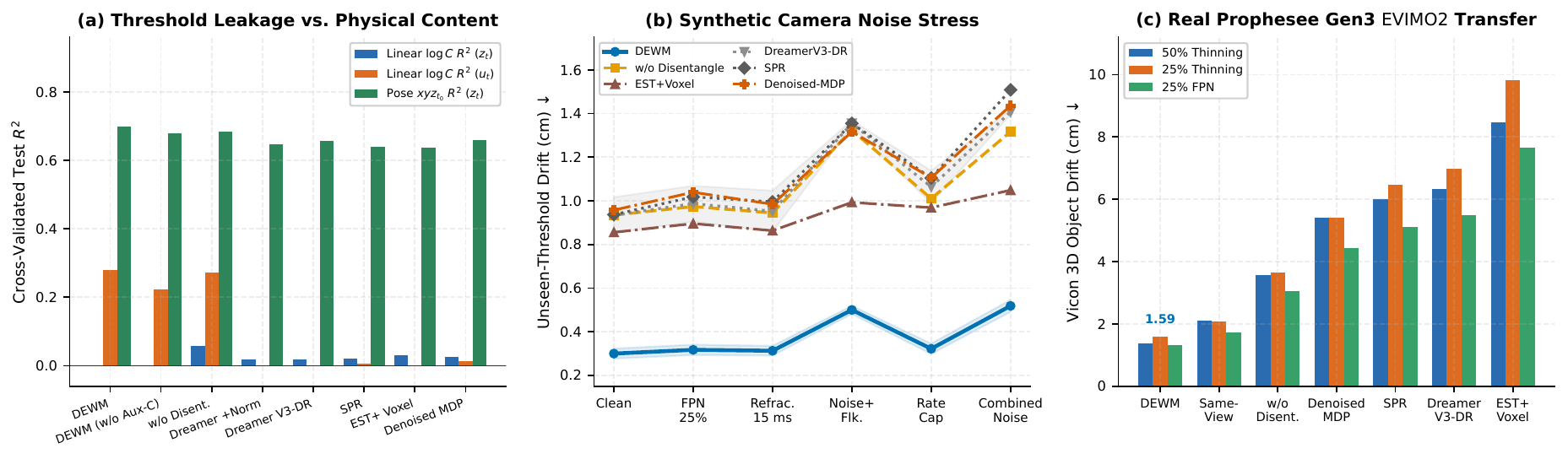}
\caption{\textbf{Threshold Probes, Synthetic Camera Noise, and Real \textsc{EVIMO2} Drift.} \emph{(a)} Threshold probes on $z_t$ and $u_t$. \emph{(b)} Unseen-threshold drift across 6 camera noise conditions. \emph{(c)} 3D Vicon object drift on real Prophesee Gen3 \textsc{EVIMO2} recordings.}
\label{fig:app_leak_stress_evimo}
\end{figure}

\textbf{Synthetic Camera Noise and Real \textsc{EVIMO2} Streams.}
Table~\ref{tab:app_stress} adds synthetic sensor perturbations to \textsc{100Hz-Test}: fixed-pattern pixel gain mismatch (25\% FPN), refractory dead time, thermal noise with illumination flicker, event-rate saturation, and all four combined (\emph{Combined Noise}). Across all six noise modes, \dewm{} outperforms all six external baselines by 0.72--1.16~cm in position error and 1.8--2.9$\times$ in unseen-threshold drift (\textbf{6.22 / 0.52~cm} under \emph{Combined Noise}), while surpassing paired-training \emph{w/o} $D_{\text{cnt}}$ on position accuracy across every condition (6.13--6.26 vs.\ 6.26--6.34~cm) and maintaining lower drift than Same-View across every condition. On real Prophesee Gen3 recordings from \textsc{EVIMO2} \cite{burner2022evimo2} (eight held-out sequences evaluating robustness to 50\%/25\% post-capture event thinning and 25\% pixel-gain noise; Table~\ref{tab:app_evimo2}, Figure~\ref{fig:app_leak_stress_evimo}c), \dewm{} achieves lower 3D object and camera RMSE than all external baselines (\textbf{21.01~cm} object and \textbf{2.84~cm} camera vs.\ 21.70--24.69~cm and 2.94--3.44~cm), reduces relative latent shift to \textbf{0.25\%--0.35\%}---an \textbf{8--13$\times$ reduction} below Same-View (2.81\%--3.45\%) and \emph{w/o} $D_{\text{cnt}}$ (2.24\%--3.70\%) and 20--160$\times$ below external baselines (7.1\%--56.9\%)---and lowers thinning/FPN 3D object drift to \textbf{1.33--1.59~cm} (23\%--34\% below Same-View at 1.72--2.09~cm and well below external baselines at 3.02--9.84~cm).

\begin{table}[!htbp]
\centering
\caption{\textbf{Synthetic Camera Noise Test (\textsc{100Hz-Test}, Pos RMSE / Unseen-$C$ Drift cm, 3 Seeds).}}
\label{tab:app_stress}
\renewcommand{\arraystretch}{1.05}
\resizebox{\textwidth}{!}{%
\begin{tabular}{@{}l|cccccc@{}}
\toprule
Model & Clean & 25\% FPN & Refractory & Thermal + Flicker & Rate Saturation & Combined Noise \\
\midrule
\textsc{DreamerV3-DR}~\blcite{hafner2025mastering}{Nature 2025} & 6.88 / 0.93 & 6.91 / 0.99 & 6.92 / 0.95 & 7.17 / 1.35 & 6.86 / 1.06 & 7.12 / 1.41 \\
\textsc{SPR}~\blcite{schwarzer2021data}{ICLR 2021} & 6.93 / 0.94 & 6.99 / 1.02 & 7.00 / 1.00 & 7.26 / 1.35 & 6.95 / 1.10 & 7.38 / 1.51 \\
\textsc{EST+Voxel}~\blcitetwo{gehrig2019end}{ICCV 2019}{zhu2019unsupervised}{CVPR 2019} & 6.95 / 0.86 & 6.96 / 0.90 & 6.96 / 0.86 & 6.97 / 0.99 & 7.07 / 0.97 & 7.04 / 1.05 \\
\textsc{Event-SSM}~\blcite{zubic2024state}{CVPR 2024} & 6.91 / 0.88 & 6.91 / 0.89 & 6.91 / 0.88 & 6.90 / 0.95 & 6.97 / 0.97 & 6.95 / 1.01 \\
\textsc{SAST}~\blcite{peng2024sast}{CVPR 2024} & 6.82 / 0.71 & 6.82 / 0.73 & 6.81 / 0.74 & 6.86 / 0.87 & 6.99 / 0.82 & 6.94 / 0.92 \\
\textsc{Denoised-MDP}~\blcite{wang2022denoised}{ICML 2022} & 6.92 / 0.96 & 6.92 / 1.04 & 6.97 / 0.98 & 7.22 / 1.32 & 6.92 / 1.11 & 7.22 / 1.44 \\
\midrule
\emph{w/o} Disentangle & 6.27 / 0.93 & 6.26 / 0.97 & 6.30 / 0.94 & 6.44 / 1.32 & 6.31 / 1.01 & 6.45 / 1.32 \\
\emph{w/o} Mag.--Dir. & 6.35 / 0.36 & 6.35 / 0.39 & 6.36 / 0.37 & 6.38 / 0.49 & 6.36 / 0.39 & 6.38 / 0.51 \\
\emph{w/o} $D_{\text{cnt}}$ (Paired) & 6.26 / \textbf{0.28} & 6.26 / \textbf{0.30} & 6.26 / \textbf{0.30} & 6.34 / \textbf{0.42} & 6.26 / \textbf{0.30} & 6.31 / \textbf{0.45} \\
Same-View $D_{\text{cnt}}(z_A,u_A)$ (Paired) & \textbf{6.12} / 0.31 & \textbf{6.12} / 0.32 & \textbf{6.13} / 0.32 & 6.27 / 0.51 & \textbf{6.12} / 0.33 & \textbf{6.22} / 0.53 \\
\textbf{Cross-View \dewm{} (Full)} & 6.13 / 0.30 & 6.13 / 0.32 & 6.14 / 0.31 & \textbf{6.26} / 0.50 & 6.13 / 0.32 & \textbf{6.22} / 0.52 \\
\bottomrule
\end{tabular}%
}
\end{table}

\begin{table}[!htbp]
\centering
\caption{\textbf{Real Prophesee Gen3 (\textsc{EVIMO2}) Results (8 Held-Out Sequences, 3 Seeds).}}
\label{tab:app_evimo2}
\renewcommand{\arraystretch}{1.05}
\resizebox{0.92\textwidth}{!}{%
\begin{tabular}{@{}l|cc|ccc@{}}
\toprule
Model & \multicolumn{2}{c|}{Raw Vicon RMSE (cm)} & \multicolumn{3}{c}{Rel.\ Latent Shift (\%) / Obj Drift (cm)} \\
 & Obj & Cam & 50\% Thinning & 25\% Thinning & 25\% FPN \\
\midrule
\textsc{DreamerV3-DR}~\blcite{hafner2025mastering}{Nature 2025} & 23.12 & 3.19 & 40.2\% / 6.32 & 42.8\% / 6.98 & 35.5\% / 5.50 \\
\textsc{SPR}~\blcite{schwarzer2021data}{ICLR 2021} & 24.23 & 3.14 & 33.5\% / 5.99 & 36.9\% / 6.47 & 29.6\% / 5.10 \\
\textsc{EST+Voxel}~\blcite{gehrig2019end}{ICCV 2019} & 24.69 & 3.35 & 46.4\% / 8.47 & 56.9\% / 9.84 & 37.1\% / 7.66 \\
\textsc{Event-SSM}~\blcite{zubic2024state}{CVPR 2024} & 24.68 & 3.44 & 12.8\% / 6.22 & 16.0\% / 7.21 & 7.1\% / 3.31 \\
\textsc{SAST}~\blcite{peng2024sast}{CVPR 2024} & 21.70 & 2.94 & 33.3\% / 4.30 & 43.4\% / 5.31 & 24.1\% / 3.02 \\
\textsc{Denoised-MDP}~\blcite{wang2022denoised}{ICML 2022} & 22.78 & 3.38 & 29.7\% / 5.41 & 32.4\% / 5.41 & 26.2\% / 4.42 \\
\midrule
\emph{w/o} Disentangle & 22.31 & 3.10 & 9.1\% / 3.55 & 9.8\% / 3.64 & 7.8\% / 3.06 \\
\emph{w/o} $D_{\text{cnt}}$ (Paired) & \textbf{20.96} & 2.85 & 3.07\% / 1.58 & 3.70\% / 1.75 & 2.24\% / \textbf{1.31} \\
Same-View $D_{\text{cnt}}(z_A,u_A)$ (Paired) & 20.97 & 2.88 & 3.20\% / 2.09 & 3.45\% / 2.07 & 2.81\% / 1.72 \\
\textbf{Cross-View \dewm{} (Full)} & 21.01 & \textbf{2.84} & \textbf{0.25\% / 1.38} & \textbf{0.35\% / 1.59} & \textbf{0.28\%} / 1.33 \\
\bottomrule
\end{tabular}%
}
\end{table}

\section{Closed-Loop Control, Dynamic Threshold Switching, and Extended Horizons}

\begin{figure}[!htbp]
\centering
\includegraphics[width=0.95\textwidth]{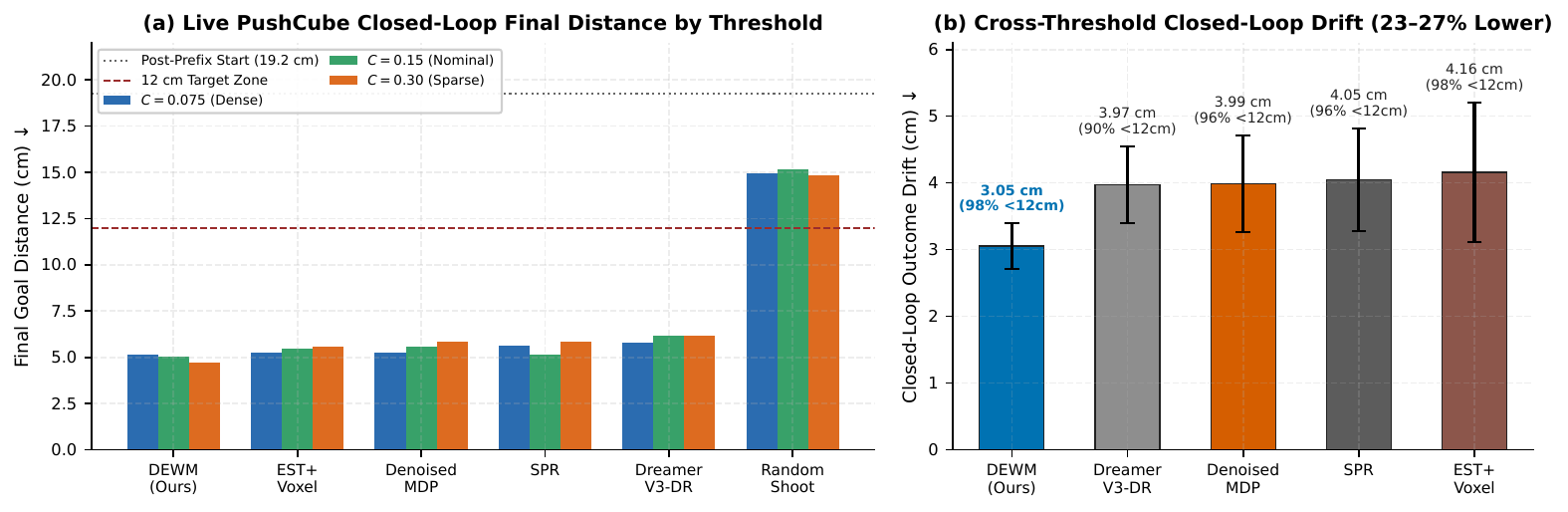}
\caption{\textbf{Closed-Loop Events-Only Pushing (ManiSkill3 \textsc{PushCube-v1}).} \emph{(a)} Closed-loop goal distance across thresholds. \emph{(b)} Cross-threshold trajectory outcome drift compared against coupled baselines.}
\label{fig:app_mpc}
\end{figure}

\textbf{Closed-Loop \textsc{PushCube-v1} Control.}
We evaluate each learned world model inside an events-only model-predictive planner on held-out ManiSkill3 \textsc{PushCube-v1} episodes across three thresholds ($C \in \{0.075, 0.15, 0.30\}$) and three seeds (Table~\ref{tab:app_mpc}, Figure~\ref{fig:app_mpc}). After a shared approach prefix (20.00~cm initial distance, 19.23~cm post-prefix), \dewm{} outperforms all six external learned world-model controllers on every metric, reaching \textbf{4.97}~$\pm$~1.14~cm final distance ($+$14.26~cm progress, \textbf{98.3\%} $<12$~cm, \textbf{92.2\%} success $<10$~cm) while lowering cross-threshold outcome drift by 23\%--27\% below multi-seed baselines (\textbf{3.05~cm} vs.\ 3.97--4.16~cm) and 15\%--34\% below single-seed event baselines (3.57--4.63~cm). Across the three paired-training variants, shared cross-view alignment yields consistent static-threshold pushing (4.81--5.02~cm terminal distance, 87.8\%--96.1\% success): Cross-View \dewm{} outperforms Same-View on terminal distance (4.97 vs.\ 5.02~cm), $<12$~cm reach (98.3\% vs.\ 93.3\%), and $<10$~cm success (92.2\% vs.\ 87.8\% with half the seed variance), while halving cross-threshold drift dispersion relative to \emph{w/o} $D_{\text{cnt}}$ (0.34 vs.\ 0.69~cm SD).

\begin{table}[!htbp]
\centering
\caption{\textbf{Closed-Loop Events-Only Pushing on ManiSkill3 \textsc{PushCube-v1} (3 Seeds).}}
\label{tab:app_mpc}
\renewcommand{\arraystretch}{1.05}
\resizebox{\textwidth}{!}{%
\begin{tabular}{@{}l|ccccccc@{}}
\toprule
Controller & Init Dist (cm) & Prefix Dist (cm) & Final Dist (cm) & Post-Prefix Prog. (cm) & Reach $<12$~cm (\%) & Success $<10$~cm (\%) & Cross-$C$ Drift (cm) \\
\midrule
Random Shooting & 20.00 & 19.23 & 14.99 (0.00) & +4.24 (0.00) & 25.0 (0.0) & 16.7 (0.0) & 0.43 (0.00) \\
\midrule
\textsc{DreamerV3-DR}~\blcite{hafner2025mastering}{Nature 2025} & 20.00 & 19.23 & 6.03 (0.56) & +13.20 (0.56) & 90.0 (3.3) & 82.2 (3.5) & 3.97 (0.58) \\
\textsc{SPR}~\blcite{schwarzer2021data}{ICLR 2021} & 20.00 & 19.23 & 5.55 (0.77) & +13.68 (0.77) & 96.1 (1.9) & 86.7 (7.3) & 4.05 (0.77) \\
\textsc{EST+Voxel}~\blcitetwo{gehrig2019end}{ICCV 2019}{zhu2019unsupervised}{CVPR 2019} & 20.00 & 19.23 & 5.43 (0.50) & +13.81 (0.50) & 98.3 (1.7) & 91.7 (3.3) & 4.16 (1.05) \\
\textsc{Event-SSM}~\blcite{zubic2024state}{CVPR 2024} & 20.00 & 19.23 & 6.14 & +13.10 & 98.3 & 86.7 & 4.63 \\
\textsc{SAST}~\blcite{peng2024sast}{CVPR 2024} & 20.00 & 19.23 & 6.42 & +12.82 & 95.0 & 85.0 & 3.57 \\
\textsc{Denoised-MDP}~\blcite{wang2022denoised}{ICML 2022} & 20.00 & 19.23 & 5.53 (0.24) & +13.70 (0.24) & 95.6 (2.5) & 89.4 (4.8) & 3.99 (0.72) \\
\midrule
\emph{w/o} $D_{\text{cnt}}$ (Paired) & 20.00 & 19.23 & \textbf{4.81} (1.03) & \textbf{+14.42} (1.03) & 97.8 (2.5) & \textbf{96.1} (3.8) & 2.83 (0.69) \\
Same-View $D_{\text{cnt}}(z_A,u_A)$ (Paired) & 20.00 & 19.23 & 5.02 (1.66) & +14.21 (1.66) & 93.3 (6.7) & 87.8 (11.7) & \textbf{2.15} (0.55) \\
\textbf{Cross-View \dewm{} (Full)} & 20.00 & 19.23 & 4.97 (1.14) & +14.26 (1.14) & \textbf{98.3} (2.9) & 92.2 (5.9) & 3.05 (0.34) \\
\bottomrule
\end{tabular}%
}
\end{table}

\textbf{Dynamic Threshold Switching and Extended Horizons.}
To evaluate robustness under abrupt mid-trajectory sensitivity transitions, we dynamically switch $C$ ($0.075 \leftrightarrow 0.30$) while maintaining continuous pixel reference brightness (Table~\ref{tab:app_dyn_switch}). Compared against multi-seed external baselines (\textsc{DreamerV3-DR}, \textsc{SPR}, \textsc{EST+Voxel}, \textsc{Denoised-MDP}), \dewm{} cuts open-loop jump peaks by \textbf{5.4--8.4$\times$} (0.34 vs.\ 1.83--2.86~cm), accelerates $\le 0.5$~cm recovery by \textbf{42--60$\times$} (2.7 vs.\ 114.8--162.7~ms), halves post-switch RMSE (1.13 vs.\ 2.08--2.84~cm), and raises Top-1 action agreement by \textbf{15.7--22.8 points} (91.7\% vs.\ 68.9\%--76.0\%). Across paired-training ablations, Cross-View \dewm{} achieves the lowest post-switch RMSE (\textbf{1.13} vs.\ 1.14--1.29~cm), highest open-loop Top-1 agreement (\textbf{91.7\%} vs.\ 90.2\%--90.6\%), closest closed-loop terminal distance (\textbf{3.19~$\pm$~0.18} vs.\ 3.39--3.54~cm), and highest success rate (\textbf{98.3\%}). Extending open-loop rollouts beyond the 0.4~s training window to 1.2~s on \textsc{100Hz-Test} ($n=123$, Table~\ref{tab:app_long_horizon}), \dewm{} cuts 1.2~s unseen-threshold drift \textbf{5.1--7.0$\times$} below all six external baselines (\textbf{0.20} vs.\ 1.02--1.39~cm), improves 0.8--1.2~s position error by 0.64--0.97~cm over Same-View (8.22 / 9.07 vs.\ 8.86 / 10.04~cm), and surpasses \emph{w/o} $D_{\text{cnt}}$ across the 0.1--0.4~s horizon (7.14 / 6.95 / 6.80 vs.\ 7.32 / 7.16 / 6.90~cm) as well as 1.2~s counterfactual planning regrets (Table~\ref{tab:swap_attrib}: 0.90 vs.\ 1.63~cm height regret, 1.08 vs.\ 1.27~cm goal regret).

\begin{table}[!htbp]
\centering
\caption{\textbf{Mid-Episode Threshold Switching ($0.075 \leftrightarrow 0.30$, 3 Seeds).}}
\label{tab:app_dyn_switch}
\renewcommand{\arraystretch}{1.05}
\resizebox{\textwidth}{!}{%
\begin{tabular}{@{}l|ccccc|cccc@{}}
\toprule
Model & \multicolumn{5}{c|}{Open-Loop Ranking (32 Candidates)} & \multicolumn{4}{c}{Closed-Loop \textsc{PushCube-v1}} \\
 & Jump Peak (cm) & Recovery $\le 0.5$cm (ms) & Post-Switch RMSE & Top-1 Agree (\%) & Spearman $\rho$ & Final Dist (cm) & Reach $<12$cm & Succ $<10$cm & Switch Drift vs.\ $0.15$ \\
\midrule
\textsc{DreamerV3-DR}~\blcite{hafner2025mastering}{Nature 2025} & 2.59 (1.46) & 161.8 & 2.84 (0.18) & 70.8 (11.2) & 0.926 & --- & --- & --- & --- \\
\textsc{SPR}~\blcite{schwarzer2021data}{ICLR 2021} & 2.86 (1.87) & 162.7 & 2.53 (0.61) & 68.9 (8.8) & 0.925 & --- & --- & --- & --- \\
\textsc{EST+Voxel}~\blcitetwo{gehrig2019end}{ICCV 2019}{zhu2019unsupervised}{CVPR 2019} & 2.04 (0.96) & 114.8 & 2.08 (0.40) & 74.3 (3.4) & 0.936 & --- & --- & --- & --- \\
\textsc{Denoised-MDP}~\blcite{wang2022denoised}{ICML 2022} & 1.83 (0.86) & 126.2 & 2.29 (0.50) & 76.0 (5.9) & 0.952 & --- & --- & --- & --- \\
\midrule
\emph{w/o} $D_{\text{cnt}}$ (Paired) & \textbf{0.28} (0.02) & \textbf{0.0} & 1.29 (0.26) & 90.2 (3.0) & \textbf{0.995} & 3.39 (0.61) & \textbf{98.3} (2.9) & \textbf{98.3} (2.9) & 3.96 (1.28) \\
Same-View $D_{\text{cnt}}(z_A,u_A)$ (Paired) & 0.31 (0.01) & 0.3 & 1.14 (0.10) & 90.6 (2.4) & 0.993 & 3.54 (0.18) & \textbf{98.3} (2.9) & 94.2 (3.8) & \textbf{3.61} (0.86) \\
\textbf{Cross-View \dewm{} (Full)} & 0.34 (0.09) & 2.7 & \textbf{1.13} (0.29) & \textbf{91.7} (3.4) & 0.994 & \textbf{3.19} (0.18) & \textbf{98.3} (2.9) & \textbf{98.3} (2.9) & 4.21 (0.84) \\
\bottomrule
\end{tabular}%
}
\end{table}

\begin{table}[!htbp]
\centering
\caption{\textbf{Extended-Horizon Prediction on \textsc{100Hz-Test} ($n=123$, Pos RMSE / Unseen-$C$ Drift / Disp.\ Err cm, 3 Seeds).}}
\label{tab:app_long_horizon}
\renewcommand{\arraystretch}{1.02}
\resizebox{\textwidth}{!}{%
\begin{tabular}{@{}l|ccccc@{}}
\toprule
Model & 0.1~s ($0.41^\star$) & 0.2~s ($0.85^\star$) & 0.4~s ($1.86^\star$) & 0.8~s ($3.81^\star$) & 1.2~s ($4.99^\star$) \\
\midrule
\textsc{DreamerV3-DR}~\blcite{hafner2025mastering}{Nature 2025} & 7.28 / 0.88 / 2.66 & 7.51 / 0.89 / 3.82 & 8.05 / 0.91 / 5.56 & 8.88 / 0.95 / 7.94 & 9.31 / 1.02 / 9.15 \\
\textsc{SPR}~\blcite{schwarzer2021data}{ICLR 2021} & 7.50 / 0.90 / 2.85 & 7.79 / 0.91 / 4.01 & 8.36 / 0.95 / 5.79 & 9.42 / 1.13 / 8.40 & 9.86 / 1.23 / 9.63 \\
\textsc{EST+Voxel}~\blcitetwo{gehrig2019end}{ICCV 2019}{zhu2019unsupervised}{CVPR 2019} & 7.44 / 0.80 / 2.61 & 7.58 / 0.81 / 3.88 & 8.01 / 0.95 / 5.81 & 9.59 / 1.22 / 9.05 & 10.33 / 1.28 / 10.51 \\
\textsc{Event-SSM}~\blcite{zubic2024state}{CVPR 2024} & 7.38 / 0.80 / 2.68 & 7.53 / 0.87 / 3.91 & 7.73 / 1.03 / 5.35 & 8.28 / 1.19 / 7.30 & 8.57 / 1.39 / \textbf{8.40} \\
\textsc{SAST}~\blcite{peng2024sast}{CVPR 2024} & 7.50 / 0.82 / 2.51 & 7.61 / 0.84 / 3.71 & 8.03 / 1.00 / 5.59 & 9.06 / 1.14 / 8.48 & 10.11 / 1.22 / 10.24 \\
\textsc{Denoised-MDP}~\blcite{wang2022denoised}{ICML 2022} & 7.37 / 0.91 / 2.79 & 7.61 / 0.92 / 4.01 & 8.27 / 0.96 / 6.00 & 9.22 / 1.06 / 8.44 & 9.81 / 1.16 / 9.74 \\
\midrule
\emph{w/o} $D_{\text{cnt}}$ (Paired) & 7.32 / \textbf{0.31} / 1.57 & 7.16 / \textbf{0.29} / 2.26 & 6.90 / \textbf{0.26} / \textbf{3.64} & \textbf{7.78} / 0.23 / \textbf{7.11} & \textbf{8.35} / 0.21 / 8.56 \\
Same-View $D_{\text{cnt}}(z_A,u_A)$ (Paired) & 7.16 / 0.38 / 1.62 & 6.96 / 0.35 / \textbf{2.20} & \textbf{6.71} / 0.29 / 3.65 & 8.86 / \textbf{0.22} / 8.40 & 10.04 / \textbf{0.19} / 10.41 \\
\textbf{Cross-View \dewm{} (Full)} & \textbf{7.14} / 0.36 / \textbf{1.53} & \textbf{6.95} / 0.33 / 2.27 & 6.80 / 0.28 / 3.70 & 8.22 / 0.23 / 7.32 & 9.07 / 0.20 / 9.06 \\
\bottomrule
\end{tabular}%
}
\vspace{4pt}\parbox{\textwidth}{\raggedright\footnotesize $^\star$True mean net physical displacement (cm). \textsc{Event-SSM} and \textsc{SAST} are single-seed; all other rows average 3 seeds.}
\end{table}

\end{document}